\documentclass[a4paper,fleqn]{cas-dc}

\usepackage[numbers]{natbib}
\usepackage{subcaption}
\usepackage{pdflscape}   

\usepackage{adjustbox}

\usepackage{array}

\usepackage{pifont}
\newcommand{\cmark}{\LARGE\ding{51}} 
\newcommand{\xmark}{\LARGE\ding{55}} 
\usepackage{booktabs}    
\usepackage{caption}     
\usepackage{caption}
\usepackage{algorithm}
\usepackage{algpseudocode}   
\usepackage{float}
\usepackage{graphicx}

\def\tsc#1{\csdef{#1}{\textsc{\lowercase{#1}}\xspace}}
\tsc{WGM}
\tsc{QE}
\tsc{EP}
\tsc{PMS}
\tsc{BEC}
\tsc{DE}

\begin{document}
\let\WriteBookmarks\relax
\def\floatpagepagefraction{1}
\def\textpagefraction{.001}

\shorttitle{PhysioBind}

\shortauthors{Md Shadman Aadeeb et~al.}

\title [mode = title]{PhysioBind: Multimodal Alignment and Generation of 3D Keypoints Sequence, IMU, EMG, and Text with Explainable AI Support}                      



%

\author[1]{Md Shadman Aadeeb}[orcid=0000-0003-3254-4160]
\affiliation[1]{organization={United International University},
    addressline={United City, Madani Avenue, Badda}, 
    city={Dhaka},
    postcode={1212}, 
    country={Bangladesh}}

\author[1]{Riasat Azim}[orcid=0000-0003-3186-1834]

\author[2]{Swakkhar Shatabda}[orcid=0000-0003-4954-524X]
\cormark[1]
\ead{swakkhar.shatabda@bracu.ac.bd}

\affiliation[2]{organization={BRAC University},
    addressline={Kha 224 Pragati Sarani, Merul Badda}, 
    city={Dhaka},
    postcode={1212}, 
    country={Bangladesh}}


\cortext[cor1]{Corresponding author}



\begin{abstract}
Multimodal alignment and multimodal generation are two important technologies that are vastly used in the field of Artificial Intelligence (AI). Due to multimodal alignment,
AI models are able to detect the similarity between two different modalities of data by transforming them into a similar format of the same dimension. Multimodal generation
enables an AI model to generate one modality of data from another using this common format. In this research, 4 different modalities of data including three dimensional keypoints sequence, electromyographic (EMG) data, inertial measurement unit (IMU) data and textual data have been aligned to a shared embedding space and multimodal generation of data was
done using 4 pairs of encoders and decoders. The unpaired cross modal training method was applied in order to deal with the scarcity of paired datasets. These models resulted in the development of an Explainable AI based system that can provide insights regarding a person’s movement and motion. Moreover, the models performed effectively across several downstream applications, matching or, in some cases, surpassing the benchmarks established on the evaluated datasets. The training and testing code, along with the datasets and models, are available at the following link: \href{https://github.com/ShadmanAadeeb/ThesisPhysioBindFinal}{https://github.com/ShadmanAadeeb/ThesisPhysioBindFinal}
\end{abstract}




\maketitle

\section{Introduction}
\begin{figure*}[tH]
	\centering
	\includegraphics[width=1\textwidth]{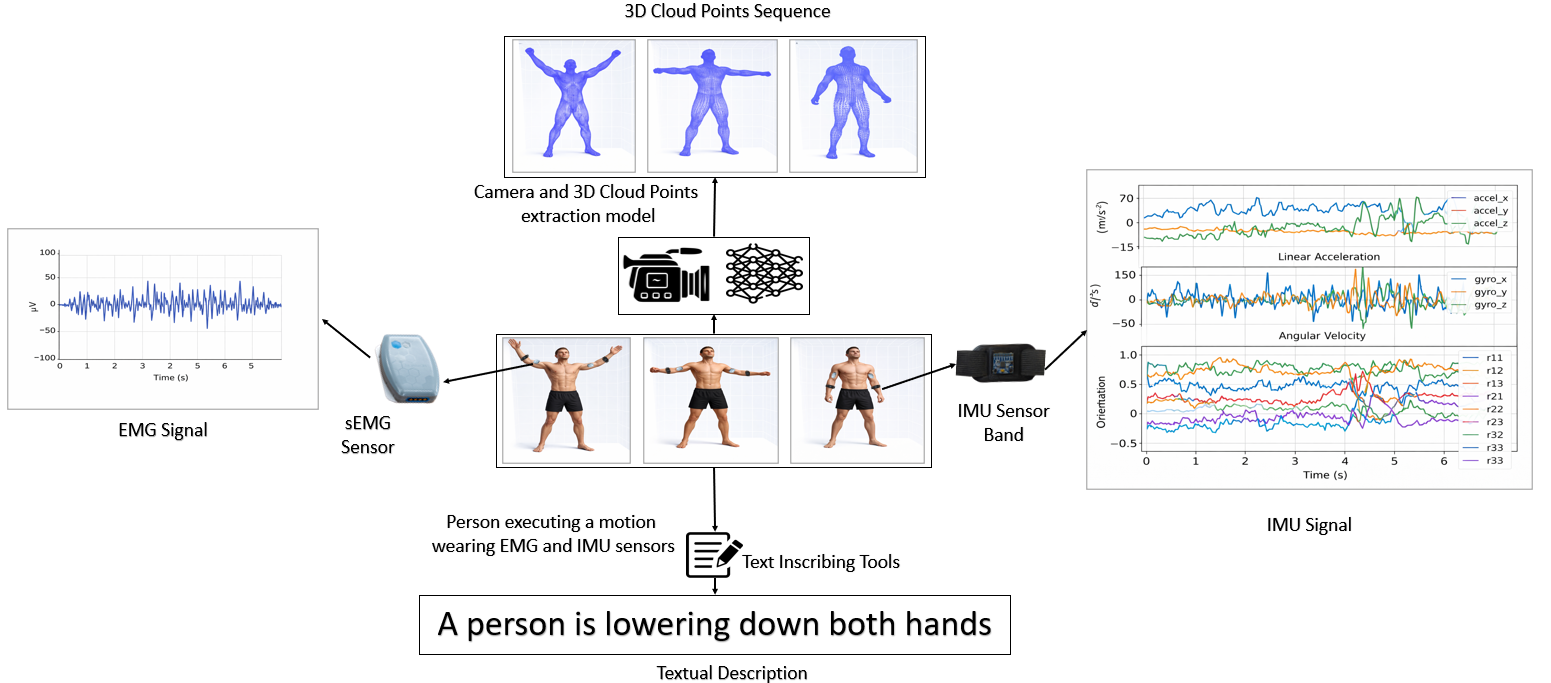}
	\caption{Four modalities of data - 3D cloud points sequence, EMG, IMU and Text being collected from a person executing a motion}
	\label{fig:introDiag}
\end{figure*}

Understanding and quantifying human motion is  essential for the fitness and rehabilitation industries. There are different modalities of data that can be obtained from human motion. Three dimensional point cloud sequences (also known as three dimensional key points sequence, three dimensional motion sequence, or pose) \cite{smplifyModel} are a useful modality for recording human motion and visualizing it. Electromyography (EMG) \cite{emgRef} signals are another important modality used to measure the level of activation of a muscle during a particular exercise or motion. Moreover, to measure the acceleration, angular velocity and orientation of different parts of the body during motion, Inertial Measurement Unit (IMU) signals \cite{imuRef} play a crucial role. Finally, since time immemorial, text based descriptions have been used to describe human motions and it is still widely used till date \cite{humanml3d}. In Figure~\ref{fig:introDiag} the four modalities used in this study: a three-dimensional point cloud sequence, electromyographic (EMG) sensors and corresponding muscle activation signals, inertial measurement unit (IMU) sensors and signals capturing body dynamics, and a textual description of the motion are illustrated.

However, most fitness and rehabilitation facilities do not have the necessary tools and arrangements to collect all of the aforementioned modalities of data for effectively analyzing human motion \cite{emgTemonUseHoyNa,imuTemonUseHoyNa,mocapTemonUseHoyNa}. This creates a practical limitation, since information from one modality cannot be directly converted into another modality. For example, by observing only EMG signals, it is not possible to directly obtain or visualize the corresponding 3D keypoint sequence of the performed motion. Similarly, by observing only IMU signals, the textual description of the performed activity cannot be directly attained. Multimodal alignment and multimodal generation can play a key role in addressing this limitation.

\begin{figure*}[t]
	\centering
	\includegraphics[width=0.95\textwidth]{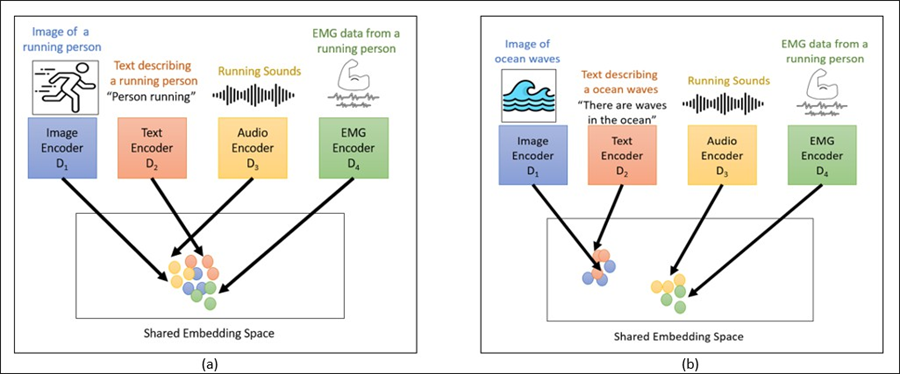}
	\caption{Multimodal alignment for $n=4$ embodied data modalities, where modality-specific encoders project image, text, audio, and EMG inputs into a shared latent embedding space. (a) Embeddings corresponding to the same event are aligned close to each other, enabling cross-modal comparison and generation. (b) Embeddings corresponding to dissimilar events are located away from each other, enabling cross-modal comparison and generation.}
	\label{fig:alignment}
\end{figure*}

Multimodal alignment is a process in which data from different modalities are transformed into a common representation of the same dimensionality, referred to as embeddings, within a shared space. In Figure \ref{fig:alignment}, a diagram illustrating the concept of multimodal alignment is shown for $n=4$ modalities. 

In the case of multimodal alignment, \(n\) encoders can be used for \(n\) data modalities, where the modality index is denoted by \(i\), with \(1 \leq i \leq n\). For each modality \(i\), an encoder \(E_i\) transforms the corresponding data \(D_i\) into an \(N\)-dimensional embedding \(M_i\). The embeddings \(M_1, M_2, \ldots, M_n\) are then mapped into a shared embedding space. Let \(j\) and \(k\) denote two distinct modality indices, where \(1 \leq j,k \leq n\) and \(j \neq k\). If data samples \(D_j\) and \(D_k\) from these two modalities represent the same event, their corresponding embeddings \(M_j\) and \(M_k\) are expected to be located close to one another in the shared embedding space.

For example, \(D_j\) may represent an image of a person running, while \(D_k\) represents the textual description ``A person is running.'' Similarly, \(D_j\) may denote audio associated with running, whereas \(D_k\) denotes the corresponding Electromyography (EMG) signals generated during the same activity. Conversely, if \(D_j\) and \(D_k\) do not represent the same event, their corresponding embeddings \(M_j\) and \(M_k\) are expected to be located far apart in the shared embedding space.

\begin{figure}
	\centering
	\includegraphics[scale=0.30]{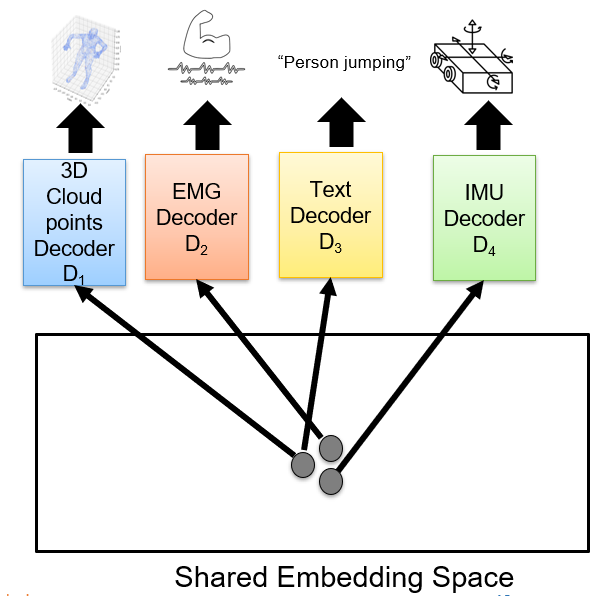}
	\caption{Multimodal generation across embodied modalities, where a latent embedding obtained from a source encoder is decoded by modality-specific decoders to synthesize corresponding pose, IMU, EMG, and textual representations of the same motion event.}
	\label{fig:generation}
\end{figure}

Multimodal generation refers to the process of converting data from one modality into another. If the embeddings in the shared embedding space are able to sufficiently capture the features of an event during encoding, a decoder can then be used to transform a given embedding into data of a different modality. In Figure \ref{fig:generation}, an example of multimodal generation is illustrated, where an embedding generated by an encoder of one modality is transformed into data belonging to other modalities.

Several research works have been conducted on multimodal alignment and multimodal generation \cite{litRev1ImageBind,litRev2Imu2Clip,litRev3AlignRec,litRev4ConnectingMultiModalCR,litRev5Sea,litRev6UniMTS,litRev7MAGE,litRev8PairedDataset}. In most of these studies, researchers have successfully performed multimodal alignment across different modalities by mapping heterogeneous data into a shared embedding space. However, multimodal generation is a more challenging task compared to alignment. This is because converting data from one modality into an embedding may result in the loss of modality-specific information. Moreover, some information that is available in one modality may not be explicitly present in another modality. The challenge becomes more significant when the available datasets are unpaired, since direct one-to-one correspondence across modalities is not always available \cite{litRev1ImageBind,unpairedDataProblem}. As a result, generating one modality from another requires the model to learn not only the common features shared across modalities, but also the modality-specific features required for reconstruction.

Although previous works have explored multimodal alignment and generation across several modality combinations, none of them have jointly focused on the four motion-related modalities considered in this work: 3D keypoint sequences, IMU signals, EMG signals, and textual descriptions. Therefore, aligning these modalities into a shared embedding space and enabling cross-modal generation among them can address the practical limitation of not having access to all sensing systems in fitness or rehabilitation centers.

Moreover, explainable artificial intelligence (XAI) has not been extensively explored in multimodal alignment- and multimodal generation-based works. Integrating XAI with such a framework can provide useful insights into the generated and aligned representations. In the context of human motion analysis, this can help interpret joint movement and muscle activation patterns more effectively, thereby increasing the practical usefulness of the system in fitness and rehabilitation applications.

Thus, the objectives of this research are as follows. Firstly, modality-specific encoders are developed to align four physiological and motion-related data modalities into a shared embedding space using an unpaired training strategy. Secondly, modality-specific decoders are developed to enable multimodal generation by reconstructing data from the embedding space. Thirdly, an explainable artificial intelligence (XAI)-based approach is developed to analyze joint engagement and muscle usage during motion. Finally, the developed models are evaluated by comparing their performance with the benchmark results reported in the original dataset papers, as well as with later studies that compared with or outperformed those benchmarks.

The rest of this article is organized as follows: Section~\ref{relatedWorks} presents the literature review and research gap. Section~\ref{methodology} describes the methodology adopted in this work. Section~\ref{sec:testing} presents the results obtained from validation and comparison using different evaluation metrics. Finally, Section~\ref{conclusion} concludes the paper by discussing the findings of this research and its limitations, shedding light on future work.

\section{Related Work}
\label{relatedWorks}
In this section, previous research works related to multimodal alignment and multimodal generation are reviewed and motion-related studies that utilize 3D pose, IMU, EMG, and text in sports and rehabilitation contexts are discussed. Finally, the key research gaps motivating the proposed work are identified.

\subsection{Multimodal alignment and generation}

Girdhar et al. \cite{litRev1ImageBind} proposed Imagebind, where six different modalities—audio, image frames, depth images, thermal images, text, and Inertial Measurement Unit (IMU) signals—are mapped into a common embedding space. An important observation from their work is that full multi-way paired data is not required during training. Instead, images are paired individually with each of the other modalities, and after training, all modalities can be successfully aligned within the same embedding space. The authors demonstrate that this shared space can be effectively used for several tasks, including cross-modal retrieval, embedding arithmetic, and even audio-to-image generation.

Similarly Moon et al. proposed IMU2CLIP \cite{litRev2Imu2Clip}, where IMU signals, text, and video are aligned into a shared embedding space. Their experiments show that this alignment enables tasks such as retrieving IMU recordings using text queries and finding relevant video clips based on IMU data. In addition, they report that encoders trained through multimodal alignment can serve as zero shot classifiers, leading to improved performance on downstream classification tasks.

Liu et al. introduced AlignRec \cite{litRev3AlignRec}, a multimodal recommendation framework designed to improve recommendation quality through alignment. Their system performs alignment at three different levels: between visual and textual content (for example, product images and descriptions), between content and categorical identifiers such as product IDs or category labels, and finally between users and items. By embedding these heterogeneous sources into a shared space, AlignRec is able to capture richer relationships between users and items.

In a related effort, Wang et al. \cite{litRev4ConnectingMultiModalCR} aligned images, text, audio, and 3D point clouds within a unified embedding space. A notable aspect of their approach is that it does not rely on fully paired multimodal data. Instead, alignment across modalities is achieved using overlapping modalities—such as text—that act as bridges between different modality pairs. This allows the encoders to be trained even when direct pairing is unavailable.

Moving beyond global alignment, Yin et al. \cite{litRev5Sea} proposed a fine-grained alignment strategy. Rather than aligning entire images and full text descriptions, their method decomposes text into individual tokens and segments images into smaller regions that act as visual tokens. Alignment is then performed at the token level, resulting in more detailed and precise associations between visual and textual elements.

Zhang et al. presented UniMTS (Unified Pre-training for Motion Time Series) \cite{litRev6UniMTS}, which focuses on aligning motion time-series data collected from smartphones and wearable devices with textual descriptions of human activities. Using a contrastive learning objective, motion signals and text are mapped into a shared embedding space. The resulting representations improve activity recognition performance and also support zero-shot classification, where activities unseen during training can still be recognized using text descriptions.

Yang et al. \cite{litRev7MAGE} proposed MAGE, which aims to bridge visual and semantic spaces to improve multimodal understanding and generation-related task execution. Their framework introduces an Intelligent Alignment Network to map visual features into the language-model embedding space, and combines an image-guided text generation loss with an image–text distance minimization loss to improve semantic consistency between visual and textual representations. MAGE can generate text responses and structured tool-use instructions from the aligned embeddings. Other modalities in this research, such as images, audio, and video, are not directly generated by the model; they are produced by external text based tools called by MAGE.

Sudarsanam et al. \cite{litRev8PairedDataset} focus primarily on semantic alignment across language, audio, and visual modalities. Using the paired AVCaps dataset, which consists of synchronized audio, video frames, and captions, their work emphasizes learning robust aligned representations rather than performing generation. Their results highlight the importance of well-curated paired datasets for cross-modal representation learning.

Liu et al. \cite{litRev9OLA} introduced OLA, an omni-modal language model capable of handling text, video, and audio inputs. Their method relies on an anchor-based alignment strategy, where video serves as the central modality for grounding. While generation is mainly limited to text outputs, the work demonstrates how anchor-based alignment can scale to more general omni-modal settings.

Cicchetti et al. \cite{litRev10Gramian} took a more theoretical approach with Gramian multimodal representation learning. They proposed a new alignment metric that can be applied to more than two modalities at the same time, including text, video, audio, and depth. Rather than focusing on generation, their work contributes a general framework for measuring and evaluating multimodal alignment.

Yue et al. \cite{litRev11InstrAug} explored instruction-augmented multimodal alignment for image–text matching. Their model is trained to predict alignment scores for image–text pairs and is optimized against human-annotated ground-truth scores. This approach improves fine-grained alignment performance, although it does not address multimodal generation.

Wang et al. \cite{newPaperLitRev1} proposed Ex-MCR, a training-efficient framework for extending existing multimodal contrastive representation spaces into a unified embedding space. Rather than training a new multimodal model from scratch or requiring paired data across all modality combinations, Ex-MCR selects one pretrained MCR space as a fixed base space and maps other pretrained MCR spaces into it through overlapping modalities. In their implementation, CLIP serves as the base image--text representation space, while CLAP provides an audio--text space and ULIP provides a 3D--image space. Ex-MCR aligns CLAP to CLIP through the shared text modality and ULIP to CLIP through the shared image modality, using lightweight projectors while keeping the pretrained encoders frozen.

Liu et al. \cite{newPaperLitRev2} propose M3Bind, a method that brings different medical imaging models into one shared space by using text as the connector. Each medical model first has its own image-text space: one for X-rays and reports, one for CT scans and reports, one for retina images and text, one for ECG signals and text, and one for pathology images and text. Instead of needing direct pairs between these medical images, such as X-ray with CT or ECG with pathology, M3Bind aligns the text parts of these models. Because each image type is already connected to its own text, aligning the text spaces also helps connect the image modalities. The result is a shared medical embedding space where different medical data types can be compared through text.

Finally, MotionBind \cite{litRev12MotionBind} extends multimodal alignment to human motion by bringing text, image/video, audio, and 3D pose data into a shared embedding space. Building on LanguageBind, it uses a MuTMoT motion encoder to align motion with language-anchored multimodal representations through contrastive learning. Beyond alignment, MotionBind also includes a motion decoder and the REALM latent diffusion model, allowing it to generate 3D motion sequences from different types of inputs.

\subsection{Use of 3D cloud points, IMU, EMG and Text}
A substantial body of prior work has explored the use of 3D cloud points, EMG Signals IMU signals and Text in sports and rehabilitation settings. A number of research works were conducted using IMU \cite{refFor7,refFor8,refFor9} which addressed a range of tasks, including classification problems such as activity recognition and terrain classification, as well as regression tasks, for example the generation of Functional Electrical Stimulation (FES) signals. Alongside IMU data, EMG signals have also been extensively investigated in these domains. The muscle activation patterns captured by EMG has been used in several studies \cite{musclesinaction,refFor11} for regression tasks such as estimating muscle activation levels, as well as for classification tasks including exercise and motion recognition. 3D human body cloud point sequence provides structured information about body posture and movement over time. Since compared to raw visual data, 3D keypoints focus directly on motion while filtering out background and appearance-related factors, it makes them well suited for applications such as motion tracking, activity classification, and rehabilitation assessment. Despite their relevance, relatively few works \cite{litRev4ConnectingMultiModalCR,litRev10Gramian} have explored 3D body representations in a multimodal learning setting, particularly in combination with other sensor-based modalities. Text-based data has also played an important role in sports and rehabilitation applications \cite{refFor15,refFor16}. Advances in natural language processing (NLP) and conversational AI have enabled systems that support personalized rehabilitation plans, provide exercise instructions, and assist with patient monitoring. For instance, text-based interfaces can deliver guidance, respond to patient queries, and analyze written feedback to track progress over time.

\subsection{Research gap}
Despite the extensive use of IMU signals, EMG signals, 3D pose sequences, and text in research, to the best of our knowledge, no prior work has performed multimodal alignment and multimodal generation across all four modalities within a single shared embedding space. Such a framework could be useful in practical scenarios where all modalities are not available due to the lack of sensors or data collection facilities \cite{emgTemonUseHoyNa,imuTemonUseHoyNa,mocapTemonUseHoyNa}. By aligning these modalities into a shared space, data from one available modality could be used to infer or generate another unavailable modality.

Furthermore, XAI can add interpretability to such a framework. It can provide insights regarding motion and physiological signals, such as joint movement and muscle activation, even when the original input data does not directly contain such information. This can make the system more useful and reliable for real-world sports and rehabilitation applications.

The existing research gaps identified from the above discussion are summarized in Table \ref{tab:multimodal_comparison}. The table compares prior works based on the modalities used, alignment, generation, and XAI. This comparison highlights the lack of a unified framework that performs alignment and generation across IMU signals, EMG signals, 3D body keypoint sequences, and text, while also incorporating explainability.

\begin{landscape}
\begin{table}[p]
\centering
\caption{Comparison of multimodal capabilities across related works}
\label{tab:multimodal_comparison}
\renewcommand{\arraystretch}{1.8}
\setlength{\extrarowheight}{3pt}

\begin{adjustbox}{max width=\linewidth}
\LARGE
\begin{tabular}{|l|c|c|c|c|c|c|c|c|c|c|c|}
\hline
\textbf{Ref} &
\textbf{Image / Video} &
\textbf{3D Key Point Sequence} &
\textbf{Text} &
\textbf{IMU} &
\textbf{Depth Image} &
\textbf{Thermal Image} &
\textbf{Audio} &
\textbf{EMG} &
\textbf{XAI} &
\textbf{Multimodal Alignment} &
\textbf{Multimodal Generation} \\
\hline
{\cite{litRev1ImageBind}}  & \cmark & \xmark & \cmark & \cmark & \cmark & \cmark & \cmark & \xmark & \xmark & \cmark & \cmark (image) \\
\hline
{\cite{litRev2Imu2Clip}}  & \cmark & \xmark & \cmark & \cmark & \xmark & \xmark & \xmark & \xmark & \xmark & \cmark & \xmark \\
\hline
{\cite{litRev3AlignRec}}  & \cmark & \xmark & \cmark & \xmark & \xmark & \xmark & \xmark & \xmark & \xmark & \cmark & \xmark \\
\hline
{\cite{litRev4ConnectingMultiModalCR}}  & \cmark & \cmark & \cmark & \xmark & \xmark & \xmark & \cmark & \xmark & \xmark & \cmark & \xmark \\
\hline
{\cite{litRev5Sea}}  & \cmark & \xmark & \cmark & \xmark & \xmark & \xmark & \xmark & \xmark & \xmark & \cmark & \cmark (text) \\
\hline
{\cite{litRev6UniMTS}}  & \xmark & \xmark & \cmark & \cmark & \xmark & \xmark & \xmark & \xmark & \xmark & \cmark & \xmark \\
\hline
{\cite{litRev7MAGE}}  & \cmark & \xmark & \cmark & \xmark & \xmark & \xmark & \xmark & \xmark & \xmark & \cmark & \cmark \\
\hline
{\cite{litRev8PairedDataset}}  & \cmark & \xmark & \cmark & \xmark & \xmark & \xmark & \cmark & \xmark & \xmark & \cmark & \xmark \\
\hline
{\cite{litRev9OLA}}  & \cmark & \xmark & \cmark & \xmark & \xmark & \xmark & \cmark & \xmark & \xmark & \cmark & \cmark (text) \\
\hline
{\cite{litRev10Gramian}} & \cmark & \xmark & \cmark & \xmark & \cmark & \xmark & \cmark & \xmark & \xmark & \cmark & \xmark \\
\hline
{\cite{litRev11InstrAug}} & \cmark & \xmark & \cmark & \xmark & \xmark & \xmark & \xmark & \xmark & \xmark & \cmark & \xmark  \\
\hline
{\cite{newPaperLitRev1}} & \cmark & \cmark & \cmark & \xmark & \xmark & \xmark & \cmark & \xmark & \xmark & \cmark & \xmark \\
\hline
{\cite{newPaperLitRev2}} & \cmark & \xmark & \cmark & \xmark & \xmark & \xmark & \xmark & \xmark & \xmark & \cmark & \cmark (text) \\

\hline
{\cite{litRev12MotionBind}} & \cmark & \cmark & \cmark & \xmark & \xmark & \xmark & \cmark & \xmark & \xmark & \cmark & \cmark (3D motion) \\
\hline
\textbf{Proposed Work}
       & \xmark & \cmark & \cmark & \cmark & \xmark & \xmark & \xmark & \cmark & \cmark & \cmark & \cmark (All modalities) \\
\hline
\end{tabular}
\end{adjustbox}

\end{table}
\end{landscape}


\section{Methodology}
\label{methodology}
\begin{figure*}[t]
    \centering
    \includegraphics[width=\linewidth]{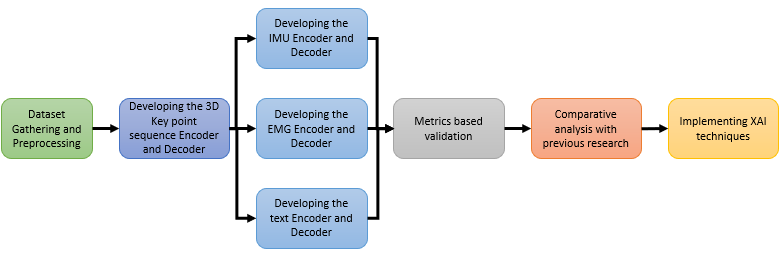}
    \caption{Flow chart illustrating the methodological steps followed in this research.}
    \label{fig:methodology}
\end{figure*}

The methodology of this research has been carefully designed considering the unpaired nature of the datasets and the data scarcity. The first step involved the collection of the datasets, followed by dataset preprocessing and preparation. The next phase involved the development of the first pair of encoder and decoder which was the 3D motion (or pose) sequence encoder and decoder respectively. Afterwards, using the 3D motion sequence encoders as the base, using the unpaired training strategy, each of the other pairs of encoders and decoders were developed for EMG, IMU as well as text. Once the models were successfully developed, they were rigorously validated. Moreover, the developed encoders and decoders were used to perform several downstream regression tasks to assess their performance by comparing with previous state of the art research works. Lastly, an XAI method was implemented considering the joint angles and muscle activation for each of the modalities. In Figure \ref{fig:methodology}, a flow chart is presented showing the different steps of the methodological approach.

\subsection{Dataset}
\label{sec:dataset}

Three publicly available datasets have been used in this research, each providing human motion data in a different modality. HumanML3D provides paired 3D human pose sequences and natural language descriptions~\cite{humanml3d}. DIP-IMU contains synchronized 3D human poses and inertial measurement unit (IMU) signals~\cite{dipimu}. The Muscles in Action dataset provides paired 3D human poses and surface electromyography (sEMG) signals recorded during physical activities~\cite{musclesinaction}. A summary of the datasets and their train--test splits is presented in Table~\ref{tab:dataset_summary}.

\subsubsection{HumanML3D Dataset}
\label{subsubsec:humanml3d}

HumanML3D contains around 14{,}000 3D human motion sequences collected from multiple motion capture datasets and unified under the AMASS framework~\cite{amassRef}. The motion data are represented as 3D keypoint sequences in SMPL format~\cite{loper2023smpl} and are sampled at 20~Hz. The recordings come from more than 300 subjects, although individual subject identities are not explicitly retained in the final dataset.

Each motion sequence is paired with multiple natural language descriptions that describe the same movement from different perspectives. By pairing each motion sequence with its corresponding descriptions, the dataset provides pose--text pairs for training and evaluation. In this work, 33{,}558 pose--text pairs were used for training and 5{,}949 pairs were used for testing.

\subsubsection{DIP-IMU Dataset}
\label{subsubsec:dip_imu}

The DIP-IMU dataset contains human motion data recorded using wearable inertial sensors together with corresponding ground-truth 3D poses. The data are sampled at 60~Hz and were collected from 10 subjects performing different everyday motions and activities. The ground-truth poses are represented as 3D keypoint sequences in SMPL format.

Each subject is equipped with 17 IMU sensors placed on different body parts, including the head, upper spine, lower spine, shoulders, arms, forearms, thighs, shanks, feet, and toes. Each IMU sensor provides 12 values per time step: 3 acceleration values and a $3 \times 3$ rotation matrix, which contributes 9 orientation values. Therefore, each sensor produces 12 values, and the 17 sensors together produce $17 \times 12 = 204$ IMU features per frame. After preprocessing, 1{,}276 pose--IMU pairs were used for training and 281 pairs were used for testing.

\subsubsection{Muscles in Action Dataset}
\label{subsubsec:muscles_in_action}

The Muscles in Action dataset provides synchronized recordings of human motion and muscle activity during physical actions. In this dataset, human motion is represented using 3D pose sequences in SMPL format, while muscle activity is represented using electromyography (EMG) signals. The pose and EMG signals are temporally aligned and sampled at 10~Hz.

Muscle activity is captured using non-invasive surface EMG sensors. In the data used in this work, signals are recorded from eight muscle groups: left and right biceps brachii, left and right latissimus dorsi, left and right quadriceps, and left and right biceps femoris. These signals provide information about muscle activation during motion. In this study, the complete available dataset was downloaded and processed. After preprocessing, 17{,}624 pose--EMG pairs were used for training and 4{,}407 pairs were used for testing.

\begin{table*}[t]
\captionsetup{justification=raggedright,singlelinecheck=false}
\centering
\caption{Summary of datasets used in this study.}
\label{tab:dataset_summary}
\small
\begin{tabular}{|l|c|c|c|c|l|}
\hline
\textbf{Dataset} & \textbf{Rate} & \textbf{Participants} & \textbf{Train Pairs} & \textbf{Test Pairs} & \textbf{Data Type} \\
\hline
HumanML3D & 20 Hz & $\sim$300 & 33{,}558 & 5{,}949 & 3D SMPL pose + text \\
DIP-IMU & 60 Hz & 10 & 1{,}276 & 281 & 3D SMPL pose + IMU \\
Muscles in Action & 10 Hz & 10 & 17{,}624 & 4{,}407 & 3D SMPL pose + sEMG \\
\hline
\end{tabular}
\end{table*}

\subsubsection{Data Preprocessing}
\label{subsec:dataset_preprocessing}

\paragraph{Text Preprocessing:}
\label{subsubsec:text_preprocessing}

The text descriptions were converted into numerical sequences before being used by the model. A vocabulary was created from the words in the dataset, along with three special tokens: \texttt{<SOS>}, \texttt{<EOS>}, and \texttt{<PAD>}. The \texttt{<SOS>} token marks the start of a sentence, the \texttt{<EOS>} token marks the end, and the \texttt{<PAD>} token is used to make all text sequences the same length.

Using this process, a vocabulary of 9{,}568 tokens was constructed. Each sentence was tokenized by replacing every word with its corresponding vocabulary index. The \texttt{<SOS>} token was added at the beginning and the \texttt{<EOS>} token was added at the end. A fixed sequence length of 137 tokens was used, which corresponds to the maximum sentence length observed in the dataset. Shorter sentences were padded with \texttt{<PAD>} tokens.

\paragraph{3D Keypoint Sequence Preprocessing:}
\label{subsubsec:smpl_preprocessing}

The 3D motion sequences were represented in SMPL format. Each sequence contains pose parameters ($\theta$) and shape parameters ($\beta$). Since this work focuses on motion patterns rather than subject-specific body shape, the shape parameters ($\beta$) were removed. This is also consistent with the assumption that muscle activation is not strongly dependent on the physical size of the corresponding muscle~\cite{muscleSizeDoesNotMatter}. After removing $\beta$, each pose is represented by the 72-dimensional pose vector $\theta$, corresponding to $24 \times 3$ axis-angle rotations.

To reduce unnecessary variation, the pelvis rotation was set to $(0,0,0)$ for all sequences. Since axis-angle representations can introduce discontinuities and learning instability, each axis-angle rotation was converted into a 6D rotation representation~\cite{sixDAngle1,sixDAngle2}. This provides a smoother and more continuous representation for neural network training. As a result, each pose frame was represented using $24 \times 6 = 144$ values.

\paragraph{IMU and EMG Signal Preprocessing:}
\label{subsubsec:imu_emg_preprocessing}

IMU and EMG signals were preprocessed to make them numerically stable and suitable for model training. Each IMU sequence was represented as a sequence of 204-dimensional feature vectors, while each EMG sequence was represented as a sequence of 8-dimensional muscle activation vectors. Missing or invalid values were handled by propagating valid values from the previous time step to preserve temporal continuity.

Each IMU and EMG channel was then standardized independently using z-score normalization. For each channel, the mean and standard deviation were computed from the dataset, and each value was transformed by subtracting the corresponding mean and dividing by the corresponding standard deviation. A small constant was added during standardization to avoid numerical instability in channels with very low variance.

\paragraph{Adjusting Different Sampling Rates and Dataset Augmentation:}
\label{subsubsec:adjust_sampling_freq}

The datasets used in this work differ in both sampling rate and sample size. HumanML3D is sampled at 20~Hz, DIP-IMU at 60~Hz, and Muscles in Action at 10~Hz. In addition, the number of available training pairs is not balanced across modalities, with 33{,}558 pose--text pairs, 1{,}276 pose--IMU pairs, and 17{,}624 pose--EMG pairs. These differences can make multimodal training biased toward larger datasets and sensitive to dataset-specific temporal patterns.

To reduce the effect of different sampling rates, temporal adjustment was applied to 3D pose, IMU, and EMG sequences during training. Each sequence was randomly stretched or compressed along the time dimension using linear interpolation. The scaling factor was selected between 0.5 and 1.5, and the minimum sequence length was fixed at 8 frames to avoid overly short sequences.

To improve robustness against differences in dataset size and small signal variations, additive Gaussian noise was also applied randomly to the augmented sequences. This introduces mild perturbations during training and helps reduce overfitting to the larger or cleaner datasets. The complete augmentation process is shown in Algorithm~\ref{alg:temporal_noise}.

\begin{algorithm}
\caption{Temporal Scaling and Gaussian Noise Augmentation}
\label{alg:temporal_noise}
\begin{algorithmic}[1]
\State \textbf{Input:} $data$, $min\_scale$, $max\_scale$, $min\_len$, $\sigma$
\State \textbf{Output:} $augmented\_data$

\State $augmented\_data \leftarrow data$

\If{random value $\geq 0.5$}
    \State Sample $scale \sim U(min\_scale, max\_scale)$
    \State $T \leftarrow$ length of $augmented\_data$
    \State $T' \leftarrow \max(min\_len, \lfloor T \cdot scale \rfloor)$
    \State Interpolate $augmented\_data$ to length $T'$
\EndIf

\If{random value $< 0.5$}
    \State Sample $\epsilon \sim \mathcal{N}(0, \sigma^2)$
    \State $\epsilon$ has the same shape as $augmented\_data$
    \State $augmented\_data \leftarrow augmented\_data + \epsilon$
\EndIf

\State \Return $augmented\_data$
\end{algorithmic}
\end{algorithm}

.\subsection{Model Architectures and Training}
\label{sec:modelArchitectures}

This section describes the architecture and training procedure of the modality-specific encoder--decoder pairs used in this work. The models are developed for 3D keypoint sequences, IMU signals, EMG signals, and text, and each modality is mapped into a shared embedding space for cross-modal alignment and generation.

\subsubsection{Pose Encoder and Decoder: Architecture and Training}
\label{sec:pose-encoder-decoder-architecture-training}

\begin{figure*}[H]
    \centering
    \includegraphics[width=0.95\linewidth]{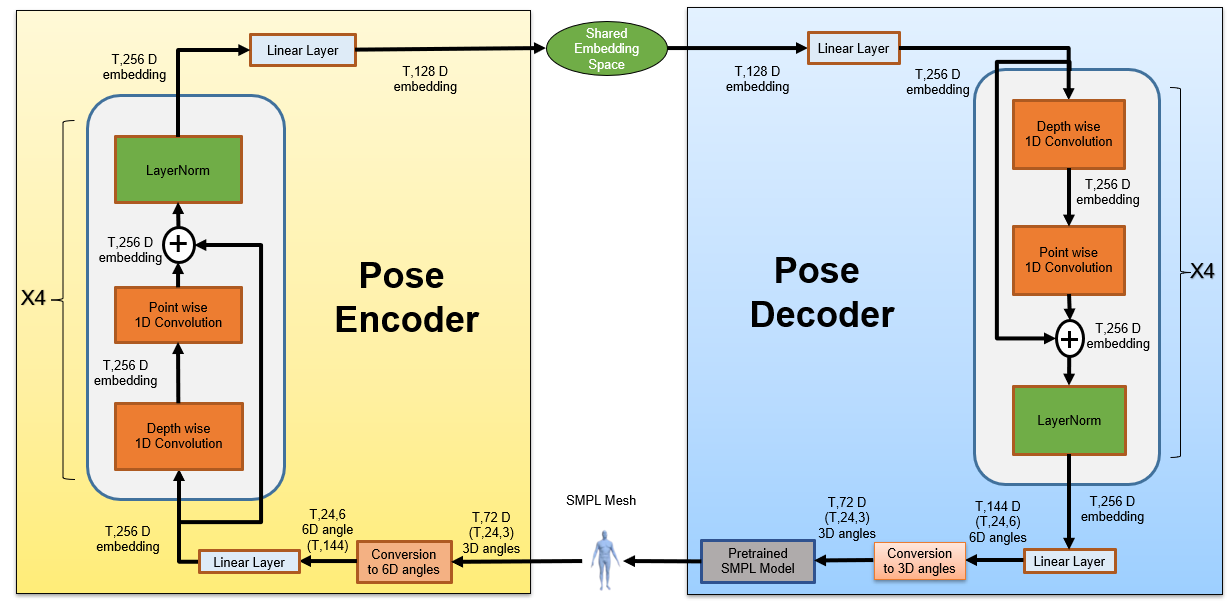}
    \caption{Architecture of the Pose Encoder and Pose Decoder.}
    \label{fig:pose-encoder-decoder}
\end{figure*}

The Pose Encoder and Pose Decoder architectures are shown in Figure~\ref{fig:pose-encoder-decoder}. The pose encoder takes a sequence of SMPL pose parameters as input. For a sequence with $T$ time steps, the original SMPL pose is represented as $T \times 72$, where each frame contains 24 axis-angle joint rotations. Before being passed to the network, these axis-angle rotations are converted into the 6D rotation representation, resulting in an input of size $T \times 144$.

In the pose encoder, the $T \times 144$ input sequence is first passed through a linear projection layer that maps each pose frame to a 256-dimensional feature vector, producing a representation of size $T \times 256$. The projected sequence is then processed by a stack of Temporal Convolution Blocks. Each block consists of a depthwise 1D convolution, GELU activation, pointwise 1D convolution, dropout, residual connection, and layer normalization.

The depthwise 1D convolution operates along the temporal dimension independently for each feature channel, allowing the model to capture local motion patterns across neighboring frames without directly mixing channel information. The pointwise 1D convolution, implemented using a kernel size of 1, operates across the channel dimension at each time step and enables interaction among feature channels. The output of the convolutional path is added to the block input through a residual connection, followed by layer normalization to stabilize the feature distribution. After the stacked Temporal Convolution Blocks, a final linear layer reduces the feature dimension from 256 to 128, producing a $T \times 128$ pose embedding in the shared latent space.

The pose decoder follows a symmetric structure. It receives a $T \times 128$ latent embedding as input and first projects it to $T \times 256$ using a linear layer. The projected representation is then processed using the same Temporal Convolution Block structure as the encoder. Finally, a linear output layer maps the features back to $T \times 144$, corresponding to the reconstructed 6D pose representation. The reconstructed 6D rotations are converted back to axis-angle format, yielding $T \times 72$ SMPL pose parameters that can be used to generate the corresponding SMPL mesh.

The pose encoder and decoder were trained jointly as a pose autoencoder. Pose sequences from all three training datasets were combined, since each dataset contains SMPL pose sequences paired with another modality. As the sequences have variable temporal lengths, they were padded within each batch, and a binary mask was used so that padded frames did not contribute to the loss computation. The training objective combines four loss terms: masked mean squared reconstruction loss, masked geodesic loss, masked velocity loss, and masked acceleration loss. The reconstruction loss enforces frame-wise recovery in the 6D pose space, while the geodesic loss measures rotation error. The velocity loss preserves first-order temporal motion consistency, and the acceleration loss encourages second-order temporal smoothness and reduces jitter.

The total training objective was formulated as a weighted sum of the reconstruction, geodesic, velocity, and acceleration losses. The reconstruction and geodesic terms were given the highest weights, while the velocity and acceleration terms were used as temporal regularizers to preserve motion consistency and reduce jitter.

The model was optimized using AdamW with a cosine annealing learning-rate scheduler. Training was performed with a batch size of 32 for a maximum of 250 epochs. Early stopping was applied based on validation loss with a patience of 25 epochs, and gradient clipping was used to improve training stability. The complete pose autoencoder training procedure is shown in Algorithm~\ref{alg:pose_autoencoder_training}. The main hyperparameters used for pose autoencoder training are summarized in Table~\ref{tab:pose_autoencoder_hyperparameters}.

\begin{table}[H]
	\centering
	\caption{Hyperparameters used for pose autoencoder training.}
	\label{tab:pose_autoencoder_hyperparameters}
	\resizebox{0.65\linewidth}{!}{
		\begin{tabular}{ll}
			\hline
			\textbf{Hyperparameter} & \textbf{Value} \\
			\hline
			Batch size & 32 \\
			
			Maximum epochs & 250 \\
			
			Learning rate & $1 \times 10^{-4}$ \\
			
			Minimum learning rate & $1 \times 10^{-6}$ \\
			
			Weight decay & $1 \times 10^{-4}$ \\
			
			Latent dimension & 128 \\
			
			Hidden dimension & 256 \\
			
			Temporal Convolution Blocks & 4 \\
			
			Dropout & 0.20 \\
			
			Early stopping patience & 25 \\
			
			Gradient clipping max norm & 1.0 \\
			
			Reconstruction loss weight & 1.0 \\
			
			Geodesic loss weight & 1.0 \\
			
			Velocity loss weight & 0.5 \\
			
			Acceleration loss weight & 0.2 \\
			\hline
		\end{tabular}
	}
\end{table}

\begin{algorithm}
\caption{Pose Encoder--Decoder Training}
\label{alg:pose_autoencoder_training}
\small
\begin{algorithmic}[1]
\State \textbf{Input:} Training pose files, validation pose files, batch size, epochs
\State \textbf{Output:} Trained pose encoder and pose decoder

\State Load pose sequences from MIA, DIP-IMU, and HumanML3D datasets

\For{each pose sequence}
    \If{pose is represented as $T \times 72$ axis-angle parameters}
        \State Convert axis-angle pose to $T \times 144$ 6D rotation representation
    \EndIf
\EndFor

\State Create padded mini-batches and corresponding valid-frame masks
\State Initialize Pose Encoder and Pose Decoder
\State Initialize AdamW optimizer
\State Initialize cosine annealing learning-rate scheduler
\State Set loss weights $\lambda_{recon}$, $\lambda_{geo}$, $\lambda_{vel}$, and $\lambda_{acc}$

\For{each epoch}
    \State Set Pose Encoder and Pose Decoder to training mode

    \For{each training batch}
        \State Move pose batch and valid-frame mask to gpu
        \State Encode pose sequence:
        \State \hspace{1em} $z \leftarrow PoseEncoder(pose, mask)$
        \State Reconstruct pose sequence:
        \State \hspace{1em} $\hat{x} \leftarrow PoseDecoder(z, mask)$

        \State Compute masked reconstruction loss $\mathcal{L}_{recon}$
        \State Compute masked geodesic loss $\mathcal{L}_{geo}$
        \State Compute masked velocity loss $\mathcal{L}_{vel}$
        \State Compute masked acceleration loss $\mathcal{L}_{acc}$

        \State Compute total loss:
        \State \hspace{1em} $\mathcal{L}_{total} =
        \lambda_{recon}\mathcal{L}_{recon}
        + \lambda_{geo}\mathcal{L}_{geo}
        + \lambda_{vel}\mathcal{L}_{vel}
        + \lambda_{acc}\mathcal{L}_{acc}$

        \State Backpropagate $\mathcal{L}_{total}$
        \State Apply gradient clipping
        \State Update model parameters using AdamW
    \EndFor

    \State Update learning rate using the scheduler
    \State Set Pose Encoder and Pose Decoder to evaluation mode
    \State Compute validation loss using the same loss formulation

    \If{validation loss improves}
        \State Save Pose Encoder and Pose Decoder checkpoint
        \State Reset early stopping counter
    \Else
        \State Increase early stopping counter
    \EndIf

    \If{early stopping criterion is satisfied}
        \State Stop training
    \EndIf
\EndFor

\State \textbf{return} trained Pose Encoder and Pose Decoder
\end{algorithmic}
\end{algorithm}

\subsubsection{EMG/IMU Encoder and Decoder: Architecture and Training}
\label{sec:emg-imu-encoder-decoder-architecture-training}

\begin{figure*}[H]
    \centering
    \includegraphics[width=1\linewidth]{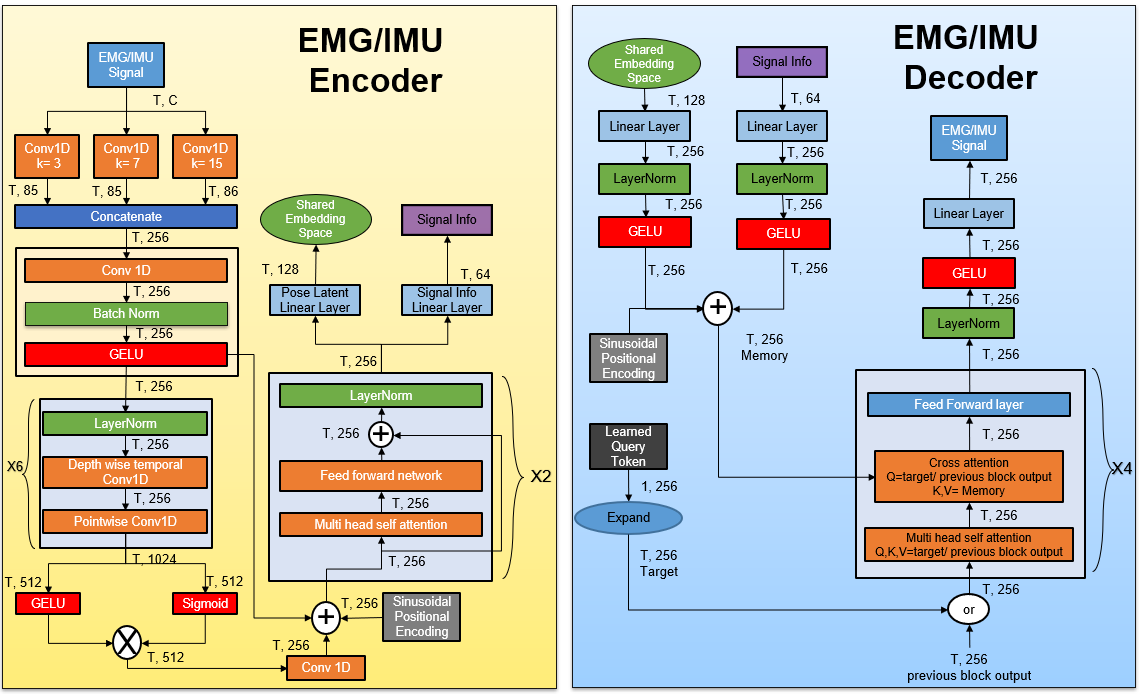}
    \caption{Architecture of the EMG/IMU Encoder and Decoder.}
    \label{fig:emg-imu-encoder-decoder}
\end{figure*}

The EMG/IMU Encoder and Decoder architectures are shown in Figure~\ref{fig:emg-imu-encoder-decoder}. The same architecture is used for both EMG and IMU signals, with only the input and output channel dimension changed. For EMG, the channel dimension is $C=8$, while for IMU, the channel dimension is $C=204$. Thus, a signal sequence is represented as $T \times C$, where $T$ denotes the number of time steps.

In the EMG/IMU encoder, the input signal is first processed using three parallel 1D convolutional branches. These branches capture temporal patterns at different temporal scales and produce feature maps of sizes $T \times 85$, $T \times 85$, and $T \times 86$, respectively. The three outputs are concatenated along the channel dimension, resulting in a $T \times 256$ representation. This representation is then passed through a fuse block containing a 1D convolution, batch normalization, GELU activation, and dropout. The 1D convolution combines the multi-scale features, batch normalization stabilizes the feature distribution, and GELU introduces non-linearity.

The fused $T \times 256$ representation is then passed through a sequence of residual temporal blocks. Each block first applies layer normalization, followed by a depthwise temporal 1D convolution. The depthwise convolution models local temporal dependencies independently for each channel. A pointwise 1D convolution then expands the representation to $T \times 1024$. This expanded representation is split into two equal parts of size $T \times 512$. One part is passed through GELU, while the other is passed through a sigmoid function, and the two outputs are multiplied element-wise. This gated operation allows the network to selectively control which temporal features should be retained. A final pointwise 1D convolution maps the representation back to $T \times 256$, and the result is added residually to the fuse block output.

After the residual temporal blocks, sinusoidal positional encoding is added to preserve temporal order. The sequence is then passed through transformer encoder layers consisting of multi-head self-attention and feed-forward layers. The self-attention layer allows each time step to attend to other time steps in the sequence, while the feed-forward layer refines the attended representation. Residual connections and layer normalization are used to stabilize the output. The final encoder representation is passed into two separate branches: a pose-latent branch and a signal-information branch. The pose-latent branch produces a $T \times 128$ embedding aligned with the shared pose embedding space, while the signal-information branch produces a $T \times 64$ signal-specific representation. This separation allows the model to encode motion-related information in the shared latent space while retaining additional modality-specific details required for signal reconstruction, following the latent representation strategy used in~\cite{lee2021private}.

The EMG/IMU decoder takes two inputs: the shared pose embedding of size $T \times 128$ and the signal-specific information of size $T \times 64$. These two inputs are processed by separate projection branches, each consisting of a linear layer, layer normalization, GELU activation, and dropout. Both branches produce $T \times 256$ representations, which are added together to form the decoder memory. Sinusoidal positional encoding is added to this memory to preserve temporal information.

The decoder also uses a learned query token of size $1 \times 256$, which is expanded along the temporal dimension to form a $T \times 256$ target sequence. This target sequence is combined with the projected pose representation and positional encoding before being passed to a stack of transformer decoder blocks. In each decoder block, multi-head self-attention is first applied to the target sequence, where the query, key, and value are all derived from the target. Cross-attention is then applied, where the query is obtained from the target sequence, while the key and value are obtained from the decoder memory. This allows the decoder to generate the output signal by attending to both shared pose information and signal-specific information. A feed-forward layer further refines the representation. After four decoder blocks, the resulting $T \times 256$ representation is passed through layer normalization, a linear layer, GELU activation, dropout, and a final linear layer to produce the reconstructed signal of size $T \times C$. 

\begin{table}[H]
	\centering
	\caption{Main hyperparameters used for EMG/IMU encoder--decoder training.}
	\label{tab:emg_imu_hyperparameters}
	\resizebox{0.95\linewidth}{!}{
		\begin{tabular}{ll}
			\hline
			\textbf{Hyperparameter} & \textbf{Value} \\
			\hline
			Batch size & 16 \\
			
			Maximum epochs & 100 \\
			
			Learning rate & $2 \times 10^{-4}$ \\
			
			Minimum learning rate & $1 \times 10^{-6}$ \\
			
			Weight decay & $1 \times 10^{-4}$ \\
			
			Gradient clipping max norm & 1.0 \\
			
			Early stopping patience & 20 \\
			
			Shared pose latent dimension & 128 \\
			
			Signal-specific information dimension & 64 \\
			
			Hidden dimension & 256 \\
			
			Transformer attention heads & 8 \\
			
			Transformer encoder layers & 2 \\
			
			Transformer decoder layers & 4 \\
			
			Feed-forward dimension & 512 \\
			
			Dropout & 0.10 \\
			\hline
		\end{tabular}
	}
\end{table}

During training, the previously trained pose encoder and pose decoder are kept frozen. For each paired pose--signal sample, the SMPL pose sequence is converted from axis-angle format to the 6D rotation representation and passed through the frozen pose encoder to obtain the target pose embedding. The EMG/IMU encoder then maps the corresponding signal sequence into two outputs: a pose-aligned latent embedding and a signal-specific information embedding. The pose-aligned embedding is trained to match the frozen pose embedding using latent alignment losses. It is also passed through the frozen pose decoder to reconstruct the corresponding pose sequence, ensuring that the signal encoder learns motion-relevant information.

The decoder is trained using two generation settings, as summarized in Algorithm~\ref{alg:emg_imu_training}. In the first setting, the signal is reconstructed using both the pose-aligned latent embedding and the signal-specific information embedding. In the second setting, the signal is generated using only the pose embedding and a learned null signal-information token. This enables signal generation from pose alone during inference.

The training objective combines several complementary losses. The pose reconstruction loss encourages the signal encoder to produce a pose-aligned embedding that can reconstruct the corresponding pose through the frozen pose decoder. The latent alignment loss minimizes the difference between the signal-derived embedding and the target embedding obtained from the frozen pose encoder, while the cosine alignment loss encourages both embeddings to have similar directions in the shared latent space. The signal reconstruction loss is used to recover the original EMG or IMU signal from the latent representation. The velocity and acceleration losses preserve first-order and second-order temporal consistency, respectively. In addition, the root mean square (RMS) envelope loss improves signal amplitude and envelope matching, the Fast Fourier Transform (FFT) magnitude loss preserves frequency-domain characteristics, and the correlation loss encourages waveform-level similarity. Finally, the re-encoding consistency loss ensures that a reconstructed signal, when passed again through the signal encoder, produces a pose-aligned embedding close to the original signal-derived pose embedding.

These losses jointly encourage accurate pose alignment, stable signal reconstruction, temporal consistency, and preservation of signal amplitude and frequency characteristics. The main training hyperparameters used for EMG/IMU encoder--decoder training are summarized in Table~\ref{tab:emg_imu_hyperparameters}.
\clearpage
\onecolumn
\begin{algorithm*}[!t]
\small
\caption{EMG/IMU Encoder--Decoder Training}
\label{alg:emg_imu_training}
\begin{algorithmic}[1]
\State \textbf{Input:} Paired pose--signal training data, paired pose--signal validation data, frozen Pose Encoder, frozen Pose Decoder
\State \textbf{Output:} Trained EMG/IMU Encoder and EMG/IMU Decoder

\State Load paired pose--signal sequences
\State Set signal channel dimension $C=8$ for EMG or $C=204$ for IMU
\State Load pretrained Pose Encoder and Pose Decoder
\State Freeze Pose Encoder and Pose Decoder parameters
\State Initialize EMG/IMU Encoder and EMG/IMU Decoder
\State Initialize AdamW optimizer
\State Initialize cosine annealing learning-rate scheduler
\State Set loss weights for pose, latent alignment, signal reconstruction, pose-only signal generation, and re-encoding consistency

\For{each epoch}
    \State Set EMG/IMU Encoder and Decoder to training mode

    \For{each training batch}
        \State Load pose sequence, signal sequence, and valid-frame mask
        \State Convert pose from $T \times 72$ axis-angle format to $T \times 144$ 6D rotation format

        \State Obtain target pose embedding using frozen Pose Encoder:
        \State \hspace{1em} $z_{pose} \leftarrow PoseEncoder(pose, mask)$

        \State Encode signal sequence:
        \State \hspace{1em} $(z_{signal}^{pose}, z_{signal}^{info}) \leftarrow SignalEncoder(signal, mask)$

        \State Decode pose from signal-aligned latent embedding:
        \State \hspace{1em} $\hat{pose}_{signal} \leftarrow PoseDecoder(z_{signal}^{pose}, mask)$

        \State Reconstruct signal using pose-aligned and signal-specific embeddings:
        \State \hspace{1em} $\hat{signal}_{recon} \leftarrow SignalDecoder(z_{signal}^{pose}, z_{signal}^{info}, mask)$

        \State Generate signal from pose-only embedding:
        \State \hspace{1em} $\hat{signal}_{pose} \leftarrow SignalDecoder(z_{pose}, null, mask)$

        \State Re-encode reconstructed signal:
        \State \hspace{1em} $(z_{re}, \_) \leftarrow SignalEncoder(\hat{signal}_{recon}, mask)$

        \State Compute pose reconstruction loss
        \State Compute pose velocity and acceleration losses
        \State Compute latent alignment loss between $z_{signal}^{pose}$ and $z_{pose}$
        \State Compute latent cosine loss between $z_{signal}^{pose}$ and $z_{pose}$
        \State Compute signal reconstruction loss for $\hat{signal}_{recon}$
        \State Compute signal velocity and acceleration losses for $\hat{signal}_{recon}$
        \State Compute RMS envelope, FFT magnitude, and correlation losses for $\hat{signal}_{recon}$
        \State Compute pose-only signal generation losses for $\hat{signal}_{pose}$
        \State Compute re-encoding consistency loss between $z_{re}$ and $z_{signal}^{pose}$

        \State Compute weighted total loss
        \State Backpropagate total loss
        \State Apply gradient clipping
        \State Update EMG/IMU Encoder and Decoder parameters using AdamW
    \EndFor

    \State Set EMG/IMU Encoder and Decoder to evaluation mode
    \State Compute validation losses using the same loss formulation
    \State Compute checkpoint metric from validation losses

    \If{checkpoint metric improves}
        \State Save EMG/IMU Encoder and Decoder checkpoint
        \State Reset early stopping counter
    \Else
        \State Increase early stopping counter
    \EndIf

    \State Update learning rate using the scheduler

    \If{early stopping criterion is satisfied}
        \State Stop training
    \EndIf
\EndFor

\State \textbf{return} trained EMG/IMU Encoder and EMG/IMU Decoder
\end{algorithmic}
\end{algorithm*}

\clearpage
\twocolumn

\subsubsection{Text Encoder and Decoder: Architecture and Training}
\label{sec:text-encoder-decoder-architecture-training}

The text module consists of a transformer-based text decoder and a pretrained text encoder pipeline. The text decoder is used to generate natural language descriptions from embeddings in the shared latent space, while the text encoder maps textual descriptions into the same shared space through an intermediate text-to-motion pipeline.

\begin{figure*}[H]
    \centering
    \includegraphics[width=1\linewidth]{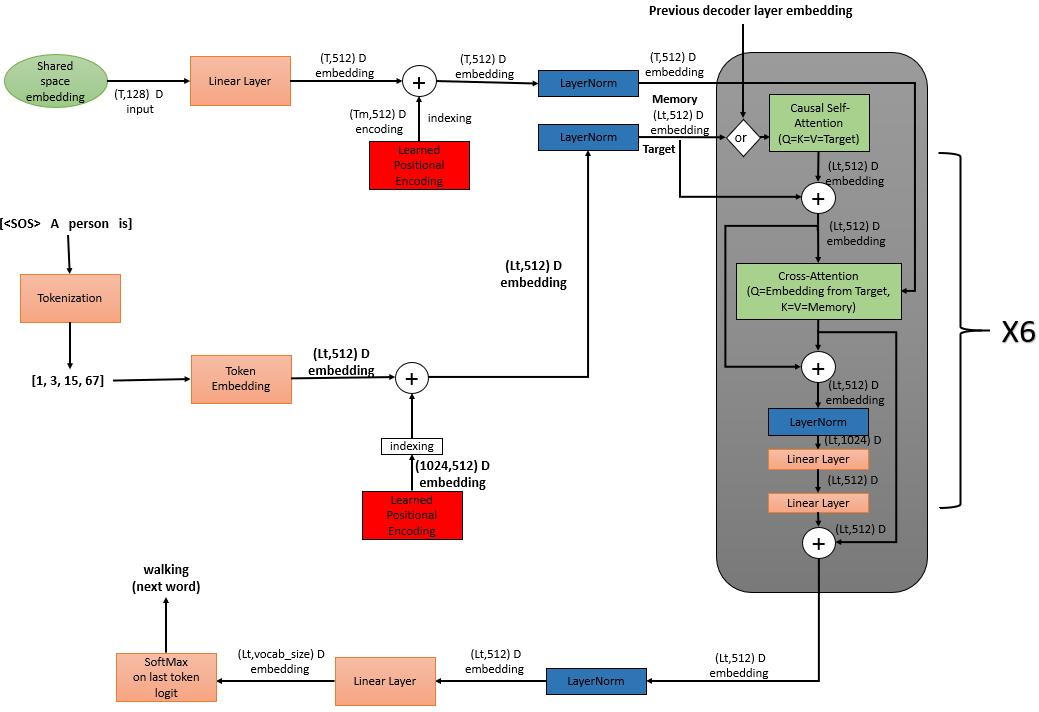}
    \caption{Transformer-based text decoder architecture. The decoder predicts the next token conditioned on previously generated text and a memory sequence obtained from the shared embedding space.}
    \label{fig:text-decoder}
\end{figure*}

The architecture of the text decoder is shown in Figure~\ref{fig:text-decoder}. The decoder follows an autoregressive transformer design, where each token is predicted using the previously generated tokens and a conditioning memory derived from the shared embedding space.

Given a partial target sentence, the previously generated tokens are first converted into token indices and passed through a token embedding layer. This produces an embedding of size $L_t \times 512$. Learned positional encodings are then added to preserve word-order information, and layer normalization is applied before attention operations.

In parallel, a memory sequence is constructed from the shared embedding space. The input shared embedding has size $T \times 128$, where $T$ denotes the temporal length of the input representation. Since the text decoder operates in a 512-dimensional feature space, the shared embedding is first projected to $T \times 512$ using a linear layer. Positional encodings are then added to preserve temporal order, followed by layer normalization. This memory sequence provides the motion context used by the decoder during text generation.

The decoder consists of six transformer decoder blocks. Each block contains causal self-attention, cross-attention, and a position-wise feed-forward network. In the causal self-attention layer, each token attends only to itself and to previous tokens, preserving the left-to-right generation process. In the cross-attention layer, the target representation acts as the query, while the memory sequence provides the key and value. This allows the generated text to be conditioned on the motion embedding. Residual connections and layer normalization are used throughout the decoder to improve training stability.

After the six decoder blocks, the output representation has size $L_t \times 512$. A final linear layer maps this representation to vocabulary logits of size $L_t \times |\mathcal{V}|$, where $|\mathcal{V}|$ is the vocabulary size. During inference, the token with the highest probability at the final position is selected as the next generated word, and the process continues until the end-of-sentence token is generated or the maximum sequence length is reached.

\begin{figure*}[H]
    \centering
    \includegraphics[width=0.95\linewidth]{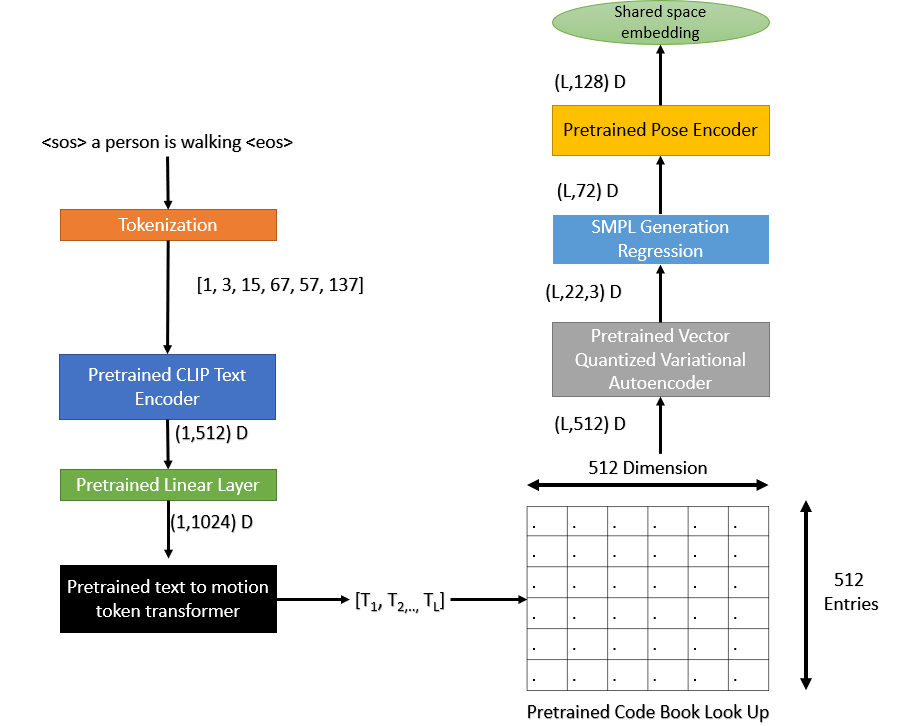}
    \caption{Text encoder pipeline composed of pretrained components. The input text is mapped to a fixed-dimensional semantic embedding using a CLIP text encoder, followed by a text-to-motion transformer that generates discrete motion tokens. These tokens are decoded into 3D joint trajectories using a VQ-VAE and subsequently converted to SMPL pose parameters via regression before being projected into the shared embedding space.}
    \label{fig:text-encoder}
\end{figure*}

The text encoder pipeline is shown in Figure~\ref{fig:text-encoder}. It is built mainly from pretrained components because training a complete text-to-sequential embedding system from scratch requires large paired datasets and substantial computational resources. Moreover, it is difficult to determine the embedding sequence length from text. The purpose of this encoder is to convert a text description into a motion representation that can be projected into the shared embedding space.

Given an input sentence, the text is first tokenized using the tokenizer associated with the pretrained CLIP model. The pretrained CLIP text encoder maps the token sequence into a fixed-dimensional sentence embedding of size $1 \times 512$. This embedding summarizes the semantic content of the input sentence and is used as a conditioning signal for the subsequent text-to-motion module.

The CLIP embedding is then passed through a pretrained linear projection that maps it from $1 \times 512$ to $1 \times 1024$. This projected representation matches the feature dimension expected by the pretrained text-to-motion transformer. The transformer then generates a variable-length sequence of discrete motion tokens,
\[
[T_1, T_2, \dots, T_L],
\]
where each $T_t$ is an integer index corresponding to an entry in a learned motion codebook.

A pretrained codebook lookup is then applied. The codebook contains $K=512$ learned motion embeddings, each with dimension 512. Each generated token selects one codebook vector, producing a continuous latent motion sequence of size $L \times 512$. This latent sequence is decoded using a pretrained Vector Quantized Variational Autoencoder (VQ-VAE), which outputs 3D joint trajectories of shape $L \times 22 \times 3$.

Since the generated 3D joint trajectories are not directly represented as SMPL pose parameters, they are converted to SMPL format using the regression procedure shown in Algorithm~\ref{alg:smpl_regression}. The regression optimizes SMPL body pose parameters so that the generated SMPL joints match the 3D joints produced by the VQ-VAE. This produces an SMPL pose sequence of size $L \times 72$. Finally, the generated SMPL pose sequence is passed through the trained pose encoder to obtain a $L \times 128$ embedding in the shared latent space. This allows text inputs to be represented in the same embedding space as pose, IMU, and EMG.

\begin{algorithm}[H]
\caption{3D Keypoint to SMPL Pose Regression}
\label{alg:smpl_regression}
\begin{algorithmic}[1]
\State \textbf{Input:} 3D joint sequence $J \in \mathbb{R}^{T \times 22 \times 3}$
\State \textbf{Output:} SMPL pose parameters $\Theta \in \mathbb{R}^{T \times 72}$

\State Initialize SMPL shape parameters $\beta \in \mathbb{R}^{10}$ to zeros
\State Initialize global orientation $\omega \in \mathbb{R}^{T \times 3}$ to zeros
\State Initialize body pose parameters $P \in \mathbb{R}^{T \times 69}$ to zeros
\State Load the SMPL body model with fixed shape parameters $\beta$

\For{each optimization iteration}
    \State Generate SMPL joints $\hat{J}$ from $(\beta, \omega, P)$
    \State Select subset $\hat{J}^{(22)}$ corresponding to 22 input joints
    \State Compute reconstruction loss:
    \State \hspace{1em} $\mathcal{L}=\frac{1}{T}\sum_{i=1}^{T}\left\| \hat{J}^{(22)}_i - J_i \right\|_2^2$
    \State Update $P$ using backpropagation to minimize $\mathcal{L}$
\EndFor

\State Construct SMPL pose vector:
\State \hspace{1em} $\Theta = [\,\omega \;|\; P\,]$
\State \Return $\Theta$
\end{algorithmic}
\end{algorithm}

The text decoder is trained using paired pose--text data. The frozen pose encoder is used as a fixed feature extractor. For each training sample, the pose sequence is converted into the 6D rotation representation when required and passed through the frozen pose encoder to obtain the shared pose embedding. This embedding is used as the memory input to the text decoder.

During training, the ground-truth text sequence is provided to the decoder, and the decoder learns to predict the next token at each position. The training objective is cross-entropy loss between the predicted token distribution and the ground-truth token labels, with padding tokens ignored. Only the text decoder parameters are updated, while the pose encoder remains fixed. The model is evaluated on the validation set after each epoch using the same loss formulation. A cosine annealing learning-rate scheduler is used, checkpoints are saved based on validation loss, and early stopping is applied when validation performance does not improve. In Algorithm \ref{alg:pose_to_text_train} the training procedure of the text decoder is presented.

\begin{algorithm}[H]
\caption{Training Procedure for Text Decoder}
\label{alg:pose_to_text_train}
\small
\begin{algorithmic}[1]
\State \textbf{Input:} Training set $\mathcal{D}_{train}$, validation set $\mathcal{D}_{val}$, frozen Pose Encoder $E_p$
\State \textbf{Output:} Trained Text Decoder $D_t$

\State Load pretrained Pose Encoder $E_p$
\State Freeze parameters of $E_p$
\State Initialize Text Decoder $D_t$
\State Initialize AdamW optimizer over trainable parameters of $D_t$
\State Initialize cosine annealing learning-rate scheduler
\State Define cross-entropy loss with padding tokens ignored

\For{each epoch}
    \State Set $D_t$ to training mode

    \For{each batch $(X_p, Y, M_t)$ in $\mathcal{D}_{train}$}
        \State Build frame-valid mask $M_p$ from pose sequence $X_p$
        \State Convert $X_p$ to 6D rotation representation if required
        \State Encode pose sequence using frozen Pose Encoder:
        \State \hspace{1em} $Z \leftarrow E_p(X_p, M_p)$
        \State Decode text logits conditioned on pose embedding:
        \State \hspace{1em} $\hat{Y} \leftarrow D_t(Z, Y, M_p, M_t)$
        \State Compute text generation loss $\mathcal{L}_{text}$
        \State Backpropagate $\mathcal{L}_{text}$
        \State Update parameters of $D_t$ using AdamW
    \EndFor

    \State Set $D_t$ to evaluation mode
    \State Initialize validation loss accumulator $L_{val}$

    \For{each batch $(X_p, Y, M_t)$ in $\mathcal{D}_{val}$}
        \State Build frame-valid mask $M_p$ from pose sequence $X_p$
        \State Convert $X_p$ to 6D rotation representation if required
        \State Encode pose sequence:
        \State \hspace{1em} $Z \leftarrow E_p(X_p, M_p)$
        \State Decode text logits:
        \State \hspace{1em} $\hat{Y} \leftarrow D_t(Z, Y, M_p, M_t)$
        \State Compute validation text loss
        \State Accumulate validation loss into $L_{val}$
    \EndFor

    \State Update learning rate using the scheduler

    \If{$L_{val}$ improves}
        \State Save Text Decoder checkpoint
        \State Reset early stopping counter
    \Else
        \State Increase early stopping counter
    \EndIf

    \If{early stopping criterion is satisfied}
        \State Stop training
    \EndIf
\EndFor

\State \textbf{return} trained Text Decoder $D_t$
\end{algorithmic}
\end{algorithm}

\subsection{Explainability Analysis of Learned Embeddings}
\label{sec:xai}

To analyze the contribution of individual joints and muscle activations to the learned embedding space, an occlusion-based explainability method is employed, as summarized in Algorithm~\ref{alg:xai_occlusion}. The objective of this analysis is to quantify how sensitive the produced embeddings are to perturbations in specific pose joints or EMG channels.

\begin{algorithm}[H]
\caption{Occlusion-Based XAI for Pose and EMG Embeddings}
\label{alg:xai_occlusion}
\begin{algorithmic}[1]
\State \textbf{Input:} Embedding sequence $E \in \mathbb{R}^{T \times 128}$
\State \textbf{Output:} Importance scores for EMG channels and pose joints

\State Decode $E$ to EMG signals $\hat{X}_{emg} \in \mathbb{R}^{T \times 8}$
\State Decode $E$ to pose parameters $\hat{X}_{pose} \in \mathbb{R}^{T \times 72}$

\State Compute baseline EMG embedding:
\State $Z^{emg}_{base} \gets E_{emg}(\hat{X}_{emg})$
\State Compute baseline pose embedding: \State $Z^{pose}_{base} \gets E_{pose}(\hat{X}_{pose})$

\For{each EMG channel $c = 1$ to $8$}
    \State Occlude channel $c$ in $\hat{X}_{emg}$ (set to zero)
    \State Encode occluded signal: $Z^{emg}_{c} \gets E_{emg}(\hat{X}_{emg})$
    \State Compute importance $\Delta_c \gets \lVert Z^{emg}_{base} - Z^{emg}_{c} \rVert_2$
\EndFor

\For{each pose joint $j = 1$ to $23$}
    \State Occlude joint $j$ in $\hat{X}_{pose}$ by zeroing its rotations
    \State Encode occluded pose: $Z^{pose}_{j} \gets E_{pose}(\hat{X}_{pose})$
    \State Compute importance $\Delta_j \gets \lVert Z^{pose}_{base} - Z^{pose}_{j} \rVert_2$
\EndFor

\State Normalize all importance scores to $[0,1]$
\State \Return normalized EMG and pose importance scores
\end{algorithmic}
\end{algorithm}

Given a motion embedding sequence, the embedding is first decoded into both pose parameters and EMG signals using the corresponding trained decoders. These decoded signals serve as the baseline representations for the explainability analysis. The baseline embeddings are then recomputed by passing the decoded pose and EMG signals through their respective encoders.

For EMG-based analysis, each muscle channel is occluded independently by setting its activation values to zero across all time steps. The occluded EMG signal is re-encoded, and the change in the resulting embedding is measured using the Euclidean distance from the baseline embedding. A larger change indicates a higher contribution of that muscle channel to the embedding.

Similarly, for pose-based analysis, individual joints are occluded by zeroing their rotation parameters while keeping the rest of the pose unchanged. The perturbed pose sequence is re-encoded, and the deviation from the baseline embedding is computed. This deviation serves as a measure of the joint’s influence on the learned representation. The root joint is excluded from this analysis to focus on relative joint contributions.

Finally, all importance scores are normalized to enable comparison across joints and muscle channels. This occlusion-based approach provides an intuitive and model-agnostic means of interpreting how different components of human motion influence the learned embedding space.

\begin{figure*}[H]
	\centering
	\includegraphics[width=0.8\linewidth]{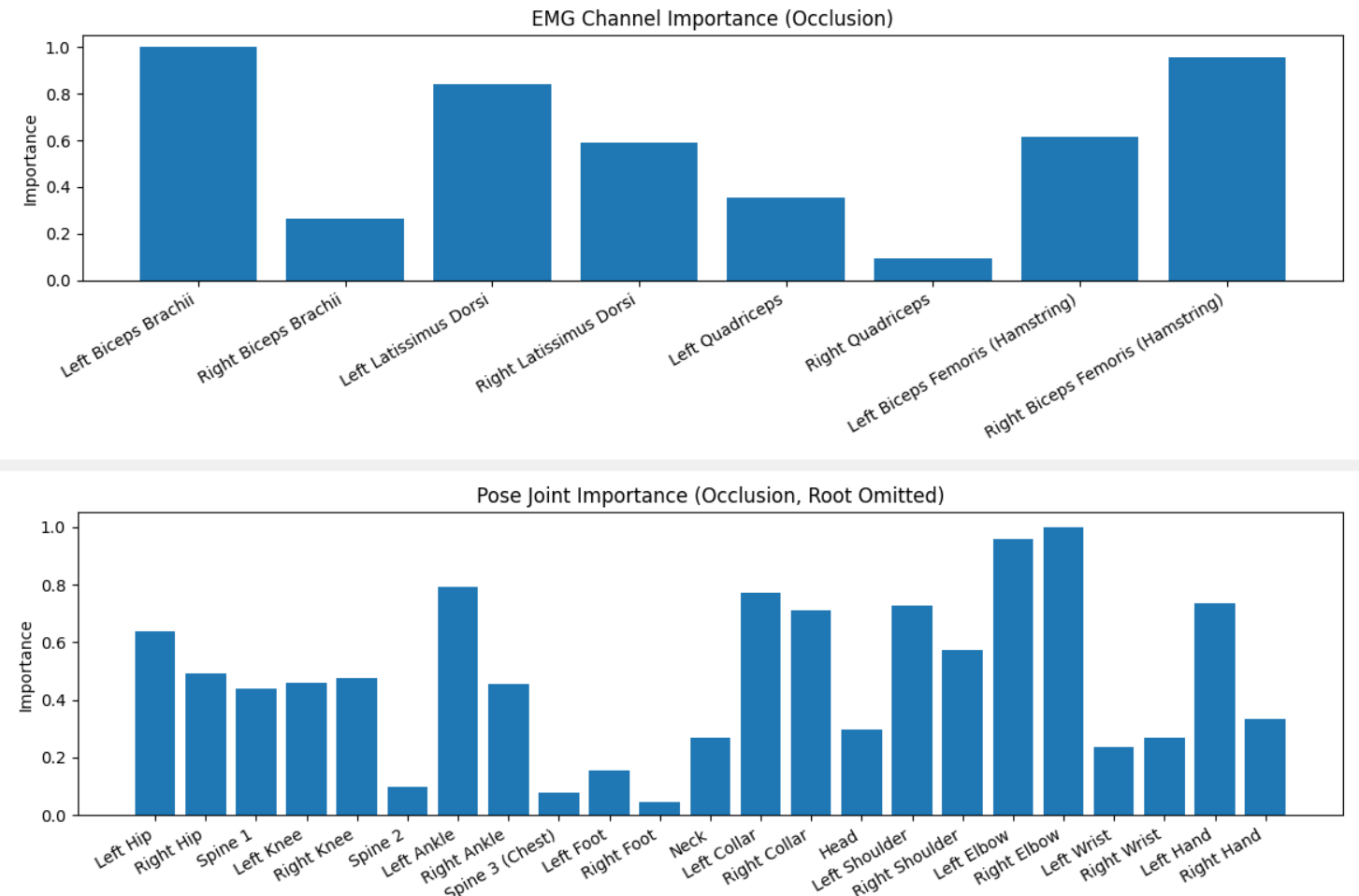}
	\caption{Occlusion-based explainability results for a jumping jack motion. Normalized importance scores indicate the relative contribution of individual EMG channels (top) and pose joints (bottom) to the learned embedding. Higher values correspond to greater sensitivity of the embedding to occlusion, highlighting key muscles and joints involved in the movement.}
	\label{fig:xai_jumping_jack}
\end{figure*}

To provide a qualitative illustration of the proposed explainability method, a representative example is shown for the \emph{jumping jack} motion. Figure~\ref{fig:xai_jumping_jack} visualizes the normalized importance scores for both EMG channels and pose joints. The EMG importance highlights muscle groups that are strongly engaged during the exercise, and the joint importance emphasizes the contribution of the different joints whilst carrying out the motion. 

\subsection{Embedding Arithmetic Module}

\begin{figure*}[H]
	\centering
	\includegraphics[height=0.35\linewidth]{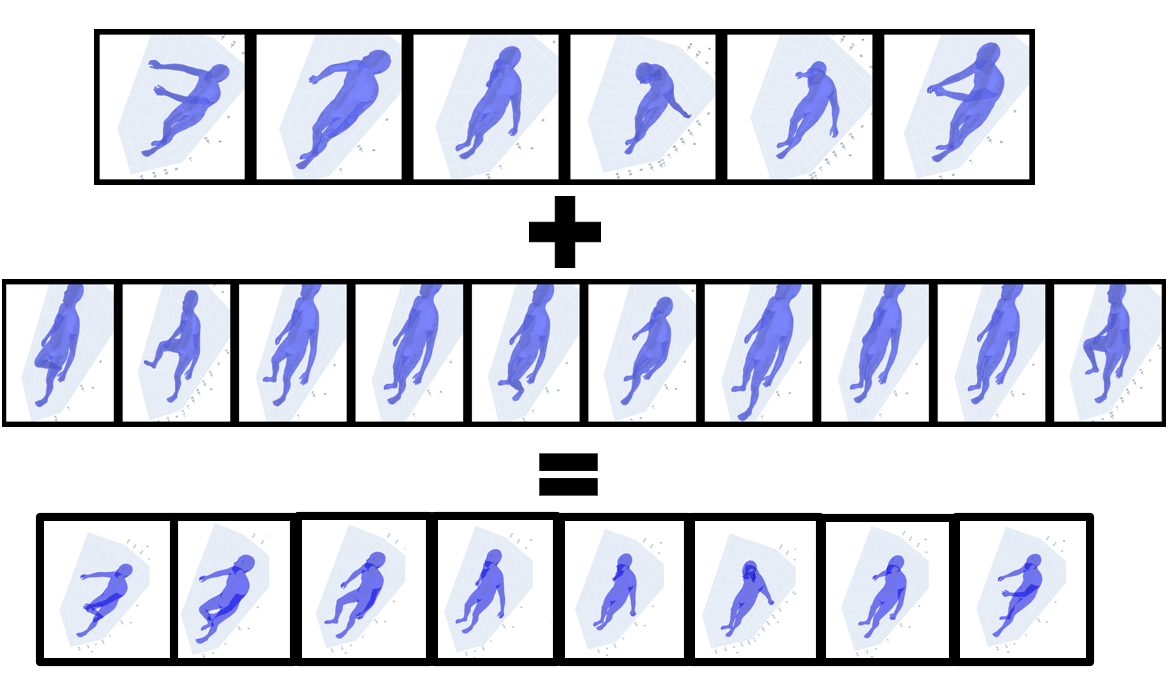}
	\caption{Example of embedding arithmetic. A pose generated from an IMU embedding (head bowing) and a pose generated from an EMG embedding (foot movement) are combined through embedding addition. The resulting pose exhibits both motions simultaneously.}
	\label{fig:embedding_arithmetic}
\end{figure*}

The learned latent embeddings can be directly manipulated using arithmetic operations to generate meaningful cross-modal outputs. This capability enables the combination of motion characteristics originating from different sensing modalities within the shared embedding space. An example of embedding arithmetic is shown in Figure~\ref{fig:embedding_arithmetic}. The first pose sequence is obtained from an IMU embedding and depicts a person bowing their head. The second pose sequence is derived from an EMG embedding and shows a person moving their feet up and down. By performing an element-wise addition of the two embeddings, a resultant embedding is produced and decoded into a pose sequence.

An important practical property of the embedding arithmetic module is that it can handle motion sequences with different temporal lengths. When two embeddings with unequal sequence lengths are selected, the longer sequence is shortened to match the shorter one by selecting intermediate frames from it. This makes both embeddings the same length before performing addition or subtraction in the latent space and allows embeddings from motion sequences of different durations to be combined easily.

The reconstructed pose captures both motion components simultaneously, exhibiting coordinated foot movement along with head bowing. This demonstrates that the shared embedding space supports meaningful compositional operations across modalities and preserves interpretable motion semantics when embeddings are combined.



\section{Testing and Evaluation}
\label{sec:testing}

After training the proposed encoder--decoder models, several tests were conducted to evaluate their reconstruction, generation, and latent-space consistency. The main purpose of these tests was to check whether each model could preserve the important information of its input modality after encoding and decoding.

The testing was performed modality-wise. First, the individual encoder-decoder pairs were tested for pose, EMG, and IMU. In addition to testing each encoder-decoder pair independently, cyclic testing was also performed by combining the encoders and decoders from these three modalities. In this setting, an input from one modality was encoded into the shared latent space, decoded into another modality, and then re-encoded or decoded back through the corresponding modality-specific modules to evaluate cross-modal consistency. The text encoder and text decoder were not tested together as a direct text autoencoding pipeline because the text encoder produced comparatively noisy latent representations. Therefore, directly decoding the embeddings from the text encoder would not give a reliable assessment of the text decoder. Text generation is discussed separately using embeddings obtained from other aligned modalities.

\subsection{Individual Encoder--Decoder Pair Testing}
\label{subsec:individual_encoder_decoder_testing}

\subsubsection{Pose Encoder and Pose Decoder}
The pose encoder and pose decoder were tested as a pose reconstruction pipeline. Each ground-truth pose sequence was first converted from SMPL axis-angle format to the 6D rotation representation. The sequence was then passed through the trained pose encoder to obtain its latent embedding, and this embedding was passed through the trained pose decoder to reconstruct the pose. The reconstructed pose was then compared with the original ground-truth pose.

\begin{figure*}[t]
    \centering
    \includegraphics[width=0.75\linewidth]{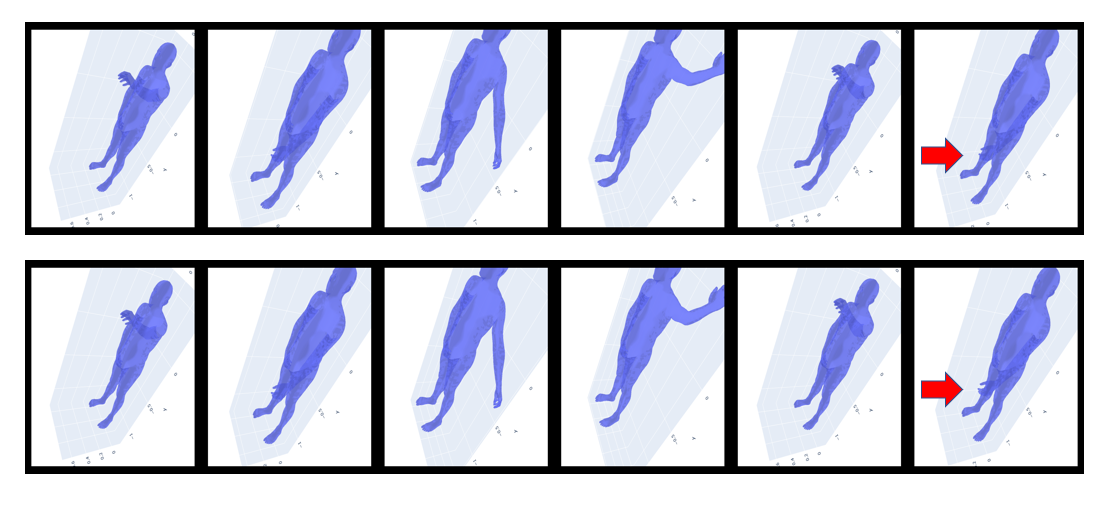}
    \caption{Comparison between ground-truth pose sequences and reconstructed pose sequences obtained using the pose encoder and pose decoder. Mild variations are highlighted in the diagram.}
    \label{fig:pose_gt_recon_comparison}
\end{figure*}

Figure~\ref{fig:pose_gt_recon_comparison} shows the ground-truth and reconstructed poses side by side. The reconstructed poses are very close to the ground-truth poses in terms of body posture, limb orientation, and overall motion structure. Some mild variations are visible in a few joint positions, as highlighted in the figure, but the overall reconstruction remains consistent with the original pose sequence.

\begin{figure*}[t]
    \centering
    \includegraphics[width=0.85\linewidth]{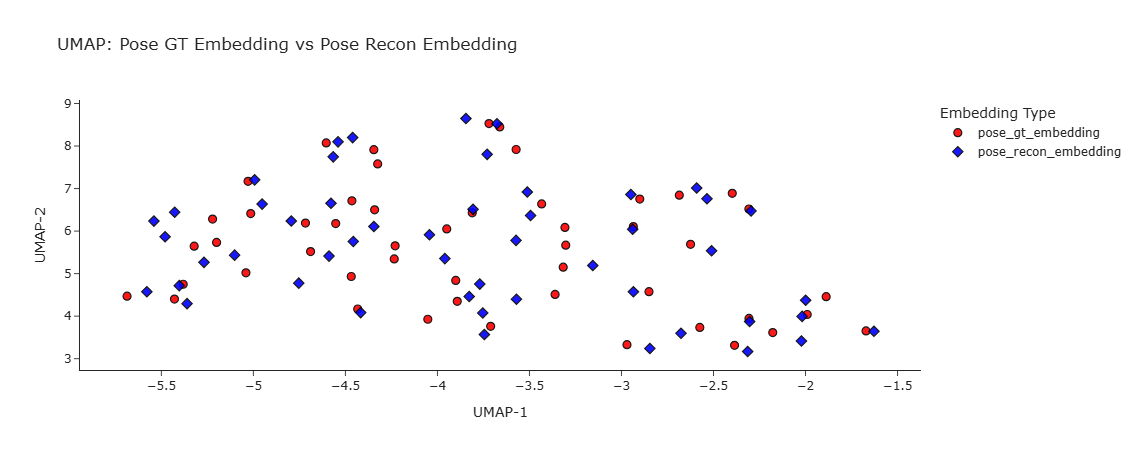}
    \caption{Distribution comparison between embeddings obtained from ground-truth pose sequences and reconstructed pose sequences.}
    \label{fig:pose_embedding_distribution}
\end{figure*}

The embeddings produced from the ground-truth poses and reconstructed poses were also compared. As shown in Figure~\ref{fig:pose_embedding_distribution}, both sets of embeddings follow almost the same distribution. This indicates that the reconstructed poses are not only visually close to the original poses, but also remain consistent in the learned latent space.

The full pose test dataset was further evaluated using geodesic joint error, pose correlation, and embedding cosine similarity. The results are presented in Table~\ref{tab:pose_encoder_decoder_testing_results}.

\begin{table}[t]
    \centering
    \caption{Pose encoder--decoder testing results.}
    \label{tab:pose_encoder_decoder_testing_results}
    \resizebox{0.95\linewidth}{!}{
        \begin{tabular}{lcc}
            \hline
            \textbf{Metric} & \textbf{Mean} & \textbf{Standard Deviation} \\
            \hline
            Geodesic joint error (degree) & 1.472868 & 0.445434 \\
            Pose correlation & 0.999042 & 0.000847 \\
            Embedding cosine similarity & 0.998856 & 0.000720 \\
            \hline
        \end{tabular}
    }
\end{table}

The mean geodesic joint error is only $1.472868^\circ$, showing that the reconstructed joint rotations are very close to the ground truth. The pose correlation is $0.999042$, which indicates that the reconstructed pose sequences preserve almost the same structural pattern as the original sequences. The embedding cosine similarity is also very high, with a mean value of $0.998856$. This confirms that the reconstructed poses remain highly consistent with the original poses in the shared latent space.

\subsubsection{EMG Encoder and EMG Decoder}
The EMG encoder and EMG decoder were tested as an EMG reconstruction pipeline. Each ground-truth EMG sequence was first normalized using the training-set statistics. The normalized EMG sequence was then passed through the trained EMG encoder to obtain the EMG latent representation and EMG-specific information. These outputs were passed through the trained EMG decoder to reconstruct the EMG signal. The reconstructed EMG signal was then compared with the original ground-truth EMG signal.

\begin{figure*}[t]
    \centering
    \includegraphics[width=0.85\linewidth]{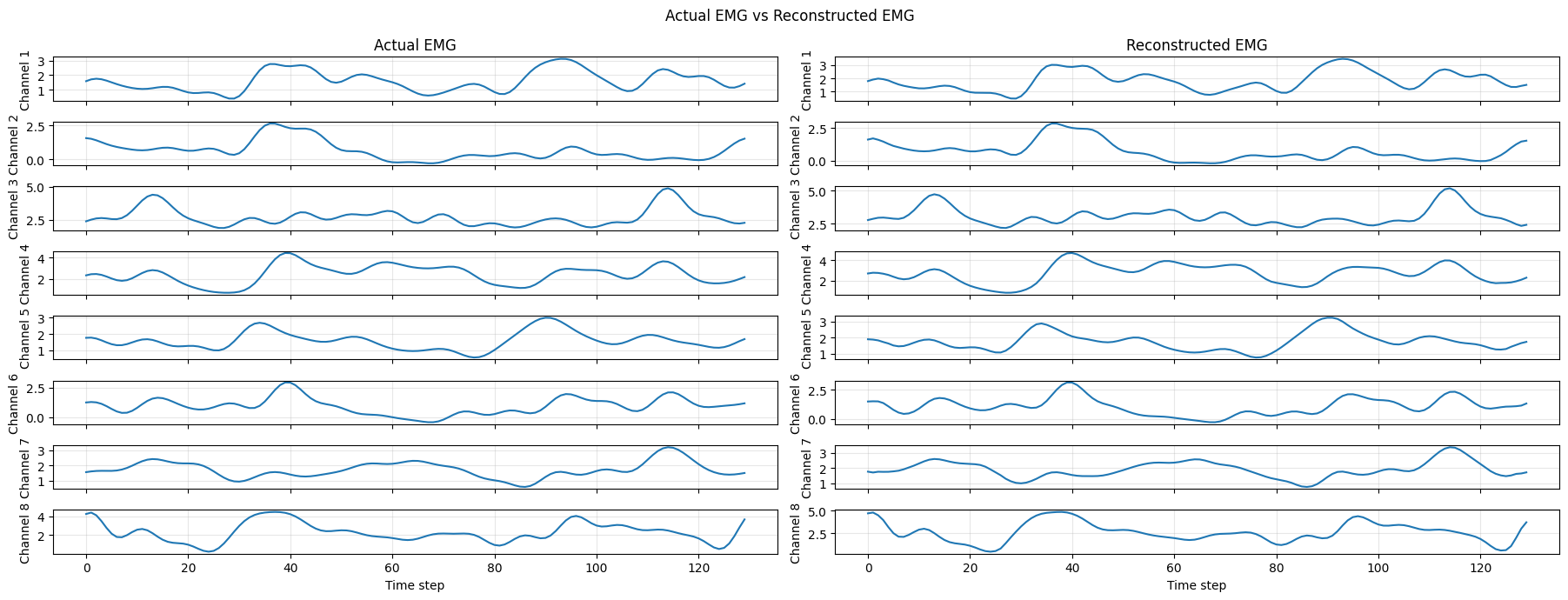}
    \caption{Comparison between ground-truth EMG signals and reconstructed EMG signals obtained using the EMG encoder and EMG decoder.}
    \label{fig:emg_gt_recon_comparison}
\end{figure*}

Figure~\ref{fig:emg_gt_recon_comparison} shows the ground-truth and reconstructed EMG signals side by side. The reconstructed EMG signals closely follow the overall activation patterns of the ground-truth signals. The main peaks, valleys, and temporal trends are preserved well, with only small differences in amplitude at some time steps.

\begin{figure*}[t]
    \centering
    \includegraphics[width=\linewidth]{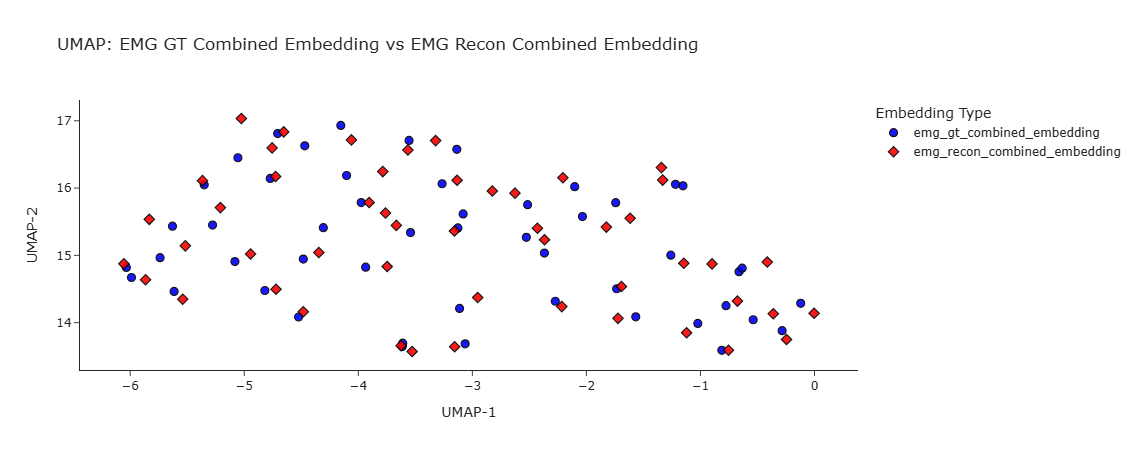}
    \caption{Distribution comparison between embeddings obtained from ground-truth EMG signals and reconstructed EMG signals.}
    \label{fig:emg_embedding_distribution}
\end{figure*}

The embeddings produced from the ground-truth EMG signals and reconstructed EMG signals were also compared. As shown in Figure~\ref{fig:emg_embedding_distribution}, both embedding groups follow a very similar distribution. This indicates that the reconstructed EMG signals remain close to the original EMG signals not only in the signal domain, but also in the learned latent space.

The full EMG test dataset was evaluated using error-based, similarity-based, and correlation-based metrics. The results are presented in Table~\ref{tab:emg_comparison_results}. Overall, the EMG encoder--decoder achieved low reconstruction errors and high similarity and correlation scores. This indicates that the reconstructed EMG signals were close to the ground-truth signals and that the model was able to preserve the main temporal and channel-wise activation patterns.

\begin{table}[t]
    \centering
    \caption{EMG encoder-decoder testing results}
    \label{tab:emg_comparison_results}
    \resizebox{0.85\linewidth}{!}{
        \begin{tabular}{lc}
            \hline
            \textbf{Metric} & \textbf{Value} \\
            \hline
            MSE & 0.004208 \\
            RMSE & 0.059814 \\
            MAE & 0.043957 \\
            NRMSE range & 0.015969 \\
            NRMSE std & 0.091003 \\
            Global cosine similarity & 0.997552 \\
            Mean frame cosine similarity & 0.997453 \\
            Mean channel cosine similarity & 0.996468 \\
            Global Pearson correlation & 0.998066 \\
            Mean channel Pearson correlation & 0.979261 \\
            \hline
        \end{tabular}
    }
\end{table}

\subsubsection{IMU Encoder and IMU Decoder}
The IMU encoder and IMU decoder were tested as an IMU reconstruction pipeline. Each ground-truth IMU sequence was first normalized using the training-set statistics. The normalized IMU sequence was then passed through the trained IMU encoder to obtain the IMU latent representation and IMU-specific information. These outputs were then passed through the trained IMU decoder to reconstruct the IMU signal. The reconstructed IMU signal was compared with the original ground-truth IMU signal.

\begin{figure*}[t]
    \centering
    \includegraphics[width=0.85\linewidth]{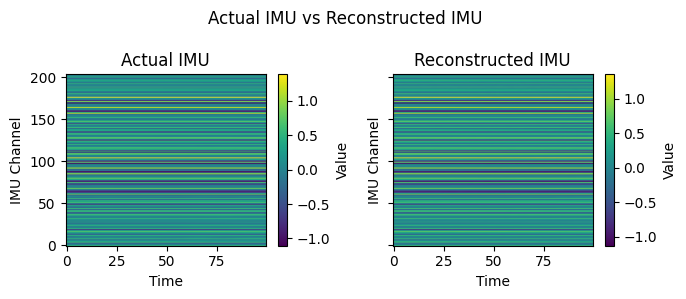}
    \caption{Comparison between ground-truth IMU signals and reconstructed IMU signals obtained using the IMU encoder and IMU decoder.}
    \label{fig:imu_gt_recon_comparison}
\end{figure*}

Figure~\ref{fig:imu_gt_recon_comparison} shows the ground-truth and reconstructed IMU signals side by side. The reconstructed IMU signals closely follow the ground-truth signal patterns and preserve the major temporal trends.

\begin{figure*}[t]
    \centering
    \includegraphics[width=0.85\linewidth]{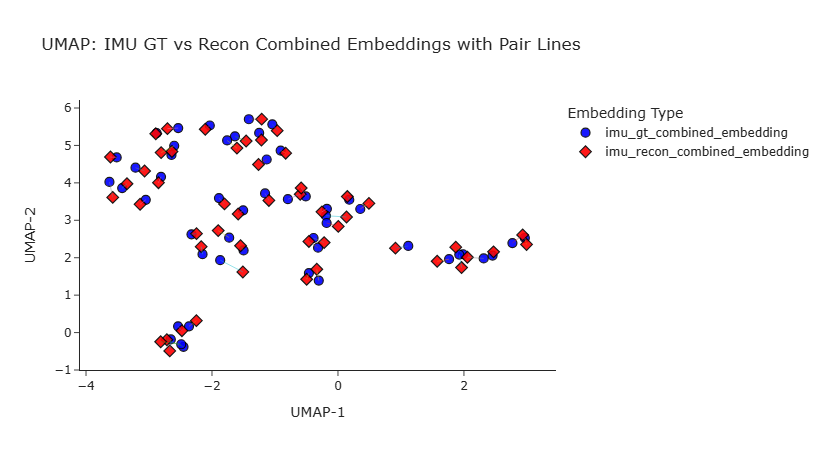}
    \caption{Distribution comparison between embeddings obtained from ground-truth IMU signals and reconstructed IMU signals.}
    \label{fig:imu_embedding_distribution}
\end{figure*}

The embeddings produced from the ground-truth IMU signals and reconstructed IMU signals were also compared. As shown in Figure~\ref{fig:imu_embedding_distribution}, both embedding groups follow a similar distribution. This suggests that the reconstructed IMU signals preserve the main latent-space characteristics of the original IMU signals.

The full IMU test dataset was evaluated using error-based, similarity-based, and correlation-based metrics. The results are presented in Table~\ref{tab:imu_encoder_decoder_testing_results}. Overall, the IMU encoder--decoder achieved good reconstruction performance at the global signal level. The range-normalized RMSE was $0.035860$, indicating that the reconstruction error was small relative to the overall IMU signal range. The global cosine similarity of $0.898358$ and global Pearson correlation of $0.897945$ show that the reconstructed IMU signals preserved the main signal direction and temporal pattern. However, the mean channel-wise cosine similarity of $0.767069$ and mean channel-wise Pearson correlation of $0.615206$ were lower than the global metrics, indicating that some individual IMU channels were reconstructed less accurately. These results are slightly lower than the EMG reconstruction results, which is expected because the IMU representation has higher dimensionality.

\begin{table}[t]
    \centering
    \caption{IMU encoder--decoder testing results.}
    \label{tab:imu_encoder_decoder_testing_results}
    \resizebox{0.85\linewidth}{!}{
        \begin{tabular}{lc}
            \hline
            \textbf{Metric} & \textbf{Value} \\
            \hline
            MSE & 0.255176 \\
            RMSE & 0.465237 \\
            MAE & 0.307787 \\
            NRMSE range & 0.035860 \\
            NRMSE std & 0.433665 \\
            Global cosine similarity & 0.898358 \\
            Mean frame cosine similarity & 0.902363 \\
            Mean channel cosine similarity & 0.767069 \\
            Global Pearson correlation & 0.897945 \\
            Mean channel Pearson correlation & 0.615206 \\
            \hline
        \end{tabular}
    }
\end{table}

\subsection{Pose and EMG Based Testing}
\label{subsec:pose_emg_based_testing}

This subsection evaluates the cross-modal consistency between pose and EMG. The purpose of this test is to examine whether a pose sequence can be converted into the shared embedding space, used to generate an EMG signal, and then converted back again into a pose sequence through the EMG encoder. This helps evaluate whether the pose and EMG models are aligned well enough to support cyclic cross-modal generation.

\subsubsection{Pose to EMG to Pose Testing}
\label{subsubsec:pose_to_emg_to_pose_testing}

In this test, the input pose sequence was first passed through the trained pose encoder to obtain the initial pose embedding. This embedding was then passed through the EMG decoder to generate an EMG signal. Since the input in this case comes from pose, no original EMG-specific information was used during generation. Instead, the EMG decoder generated the signal using only the shared pose embedding along with the learned null EMG-information token.

The generated EMG signal was then passed through the EMG encoder to obtain an EMG-based embedding. Finally, this embedding was passed through the pose decoder to reconstruct the final pose sequence. Therefore, the complete testing cycle can be represented as:
\[
Pose \rightarrow Embedding \rightarrow EMG \rightarrow Embedding \rightarrow Pose.
\]

\begin{figure*}[t]
    \centering
    \includegraphics[width=0.85\linewidth]{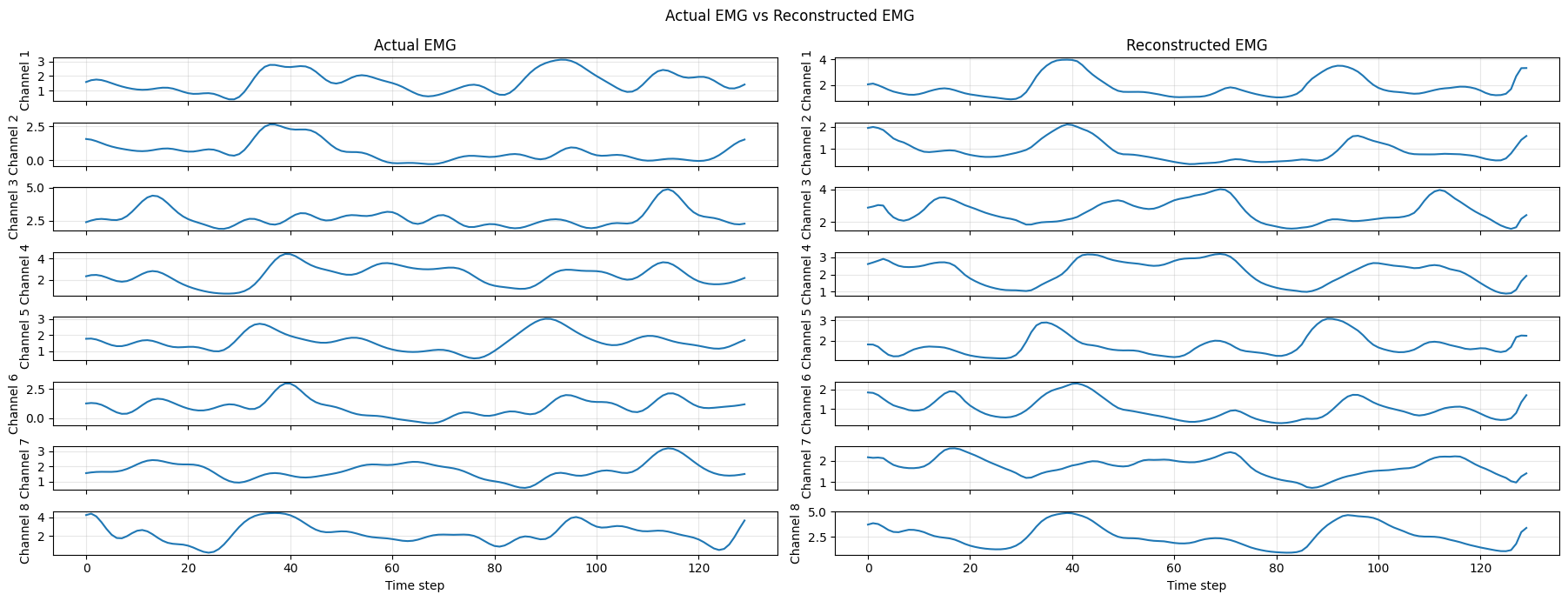}
    \caption{Comparison between ground-truth EMG signals and EMG signals generated from pose embeddings. In this setting, EMG-specific information is not used; only the shared pose embedding is used for EMG generation.}
    \label{fig:pose_to_emg_generated_comparison}
\end{figure*}

Figure~\ref{fig:pose_to_emg_generated_comparison} compares the generated EMG signal with the corresponding ground-truth EMG signal. Although the original EMG-specific information was not provided to the EMG decoder, the generated EMG still captures the main activation pattern of the ground-truth signal. The generated signal follows the overall temporal structure and muscle activation trend, although some amplitude-level differences remain. This is expected because the generation is based only on the shared pose embedding, rather than direct EMG information.

The quantitative comparison between the generated EMG and ground-truth EMG is presented in Table~\ref{tab:pose_to_emg_generation_results}. The results show that the generated EMG signal maintains a strong similarity with the ground-truth signal. The global cosine similarity is $0.906525$, and the mean frame cosine similarity is $0.908027$, indicating that the generated and ground-truth EMG signals are closely aligned in direction. The global Pearson correlation of $0.867446$ also shows that the generated EMG preserves the main temporal activation pattern. However, the mean channel Pearson correlation is lower at $0.672172$, which suggests that some muscle-specific channel variations are harder to reconstruct from pose embedding alone.

\begin{table}[t]
    \centering
    \caption{Pose-to-EMG generation results.}
    \label{tab:pose_to_emg_generation_results}
    \resizebox{0.85\linewidth}{!}{
        \begin{tabular}{lcc}
            \hline
            \textbf{Metric} & \textbf{Value} \\
            \hline
            MSE & 0.132070 \\
            RMSE & 0.326777  \\
            MAE & 0.204571  \\
            NRMSE range & 0.086580 \\
            NRMSE std & 0.496439 \\
            Global cosine similarity & 0.906525\\
            Mean frame cosine similarity & 0.908027\\
            Mean channel cosine similarity & 0.892915 \\
            Global Pearson correlation & 0.867446 \\
            Mean channel Pearson correlation & 0.672172  \\            
            \hline
        \end{tabular}
    }
\end{table}

\begin{figure*}[t]
    \centering
    \includegraphics[width=0.85\linewidth]{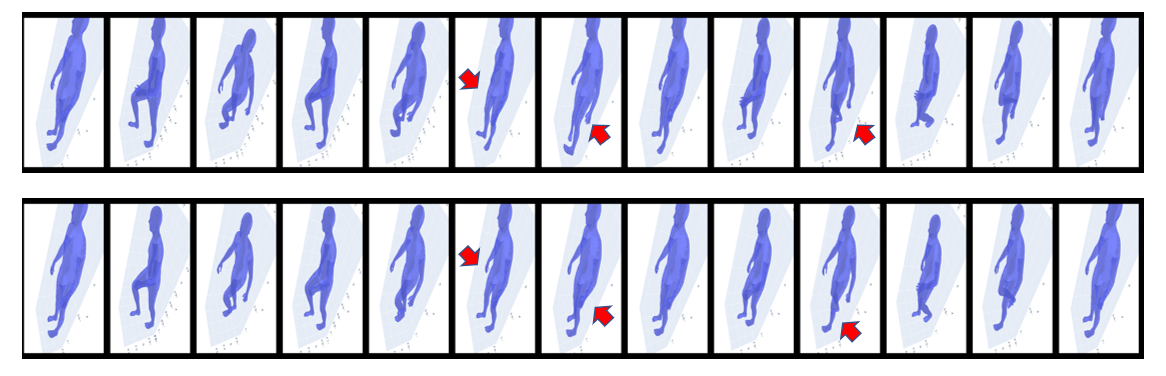}
    \caption{Comparison between the initial input pose and the final reconstructed pose after the full pose-to-EMG-to-pose cycle.}
    \label{fig:pose_to_emg_to_pose_comparison}
\end{figure*}

After generating the EMG signal, the generated EMG was passed through the EMG encoder to obtain an EMG-based embedding. This embedding was then decoded using the pose decoder to reconstruct the final pose sequence. Figure~\ref{fig:pose_to_emg_to_pose_comparison} compares the initial input pose and the final reconstructed pose obtained after the full cycle. The final pose remains close to the original input pose, showing that the motion information is largely preserved even after passing through the EMG generation and encoding stages.

The full test dataset was also evaluated using pose-level and embedding-level metrics. The results are shown in Table~\ref{tab:pose_emg_pose_cycle_results}. The mean geodesic joint error is $3.647184^\circ$, with a median value of $3.365957^\circ$, indicating that the final reconstructed pose remains close to the original input pose. The mean pose correlation is $0.995498$, showing that the overall pose structure is strongly preserved. The mean embedding cosine similarity is also high at $0.992250$, confirming that the final embedding remains close to the initial pose embedding in the shared latent space.

\begin{table}[t]
    \centering
    \caption{Pose-to-EMG-to-pose cycle testing results.}
    \label{tab:pose_emg_pose_cycle_results}
    \resizebox{1\linewidth}{!}{
        \begin{tabular}{lccc}
            \hline
            \textbf{Metric} & \textbf{Mean} & \textbf{Standard Deviation} & \textbf{Median} \\
            \hline
            Geodesic joint error (degree) & 3.647184 & 1.253640 & 3.365957 \\
            Pose correlation & 0.995498 & 0.004501 & 0.996715 \\
            Embedding cosine similarity & 0.992250 & 0.012940 & 0.995705 \\
            \hline
        \end{tabular}
    }
\end{table}

\begin{figure*}[t]
    \centering
    \includegraphics[width=0.85\linewidth]{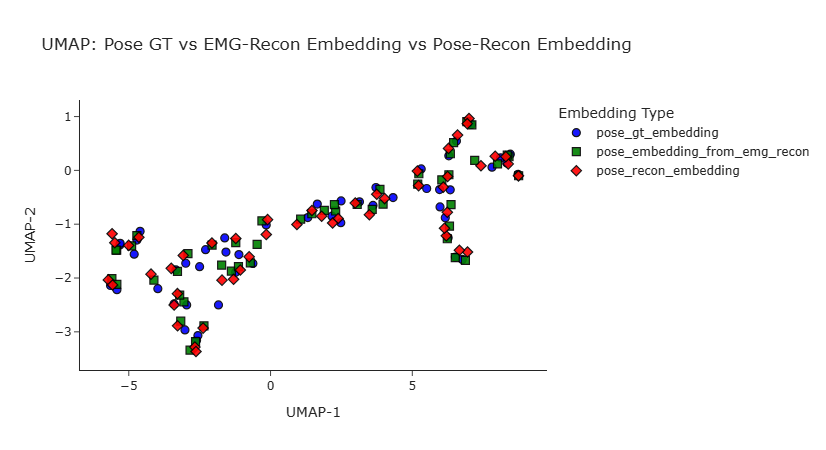}
    \caption{Comparison among the initial pose embedding, the EMG-based embedding, and the final pose embedding obtained after the pose-to-EMG-to-pose cycle.}
    \label{fig:pose_emg_pose_embedding_comparison}
\end{figure*}

Finally, the initial pose embedding, the EMG-based embedding, and the final pose embedding were compared in the shared latent space. As shown in Figure~\ref{fig:pose_emg_pose_embedding_comparison}, the embeddings remain close to one another, indicating that the shared latent representation is preserved across the pose--EMG--pose cycle. This supports the effectiveness of the alignment between the pose and EMG modalities.

\subsubsection{EMG to Pose to EMG Testing}
\label{subsubsec:emg_to_pose_to_emg_testing}

In this test, the input EMG sequence was first passed through the trained EMG encoder to obtain an EMG-based shared embedding. This embedding was then passed through the pose decoder to generate an intermediate pose sequence. The generated pose was then encoded again using the pose encoder, and the resulting pose embedding was passed through the EMG decoder to reconstruct the final EMG signal. Therefore, the complete testing cycle can be represented as:
\[
EMG \rightarrow Embedding \rightarrow Pose \rightarrow Embedding \rightarrow EMG.
\]

This test evaluates whether EMG signals can be mapped into the shared motion space, used to generate pose, and then converted back into EMG while preserving the main signal and embedding characteristics.

\begin{figure*}[t]
    \centering
    \includegraphics[width=0.75\linewidth]{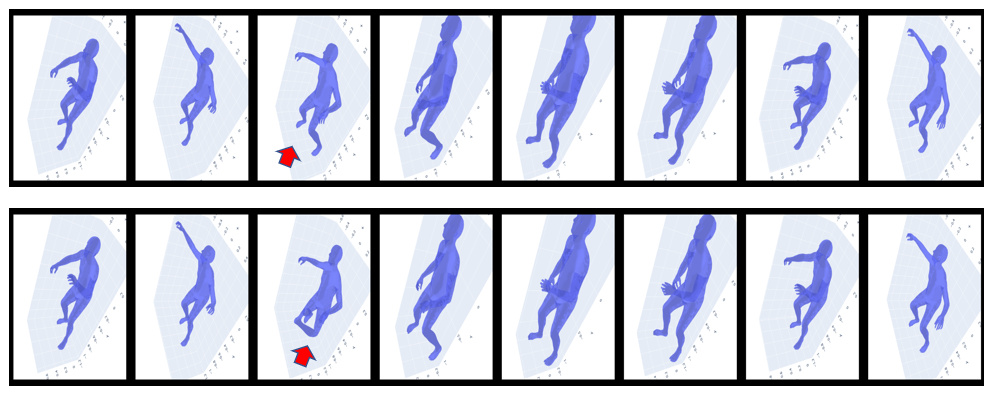}
    \caption{Comparison between the ground-truth pose and the intermediate pose generated from EMG embedding.}
    \label{fig:emg_to_pose_intermediate_comparison}
\end{figure*}

Figure~\ref{fig:emg_to_pose_intermediate_comparison} compares the intermediate generated pose with the corresponding ground-truth pose. The generated pose remains close to the ground-truth pose, showing that the EMG embedding contains sufficient motion-related information to recover the main body posture and movement structure.

The pose-level metrics for the intermediate pose are presented in Table~\ref{tab:emg_to_pose_intermediate_results}. The mean geodesic joint error is $3.636785^\circ$, with a median value of $3.363515^\circ$, indicating that the generated pose is close to the ground-truth pose in terms of joint rotation. The mean pose correlation is $0.980201$, showing that the overall pose structure is strongly preserved. The mean embedding cosine similarity is also high, with a value of $0.972790$, which confirms that the generated pose remains consistent with the EMG-derived embedding in the shared latent space.

\begin{table}[t]
    \centering
    \caption{EMG-to-pose intermediate pose testing results.}
    \label{tab:emg_to_pose_intermediate_results}
    \resizebox{1\linewidth}{!}{
        \begin{tabular}{lccc}
            \hline
            \textbf{Metric} & \textbf{Mean} & \textbf{Standard Deviation} & \textbf{Median} \\
            \hline
            Geodesic joint error (degree) & 3.636785 & 1.252105 & 3.363515 \\
            Pose correlation & 0.980201 & 0.020989 & 0.985359 \\
            Embedding cosine similarity & 0.972790 & 0.018625 & 0.977491 \\
            \hline
        \end{tabular}
    }
\end{table}

\begin{figure*}[t]
    \centering
    \includegraphics[width=0.85\linewidth]{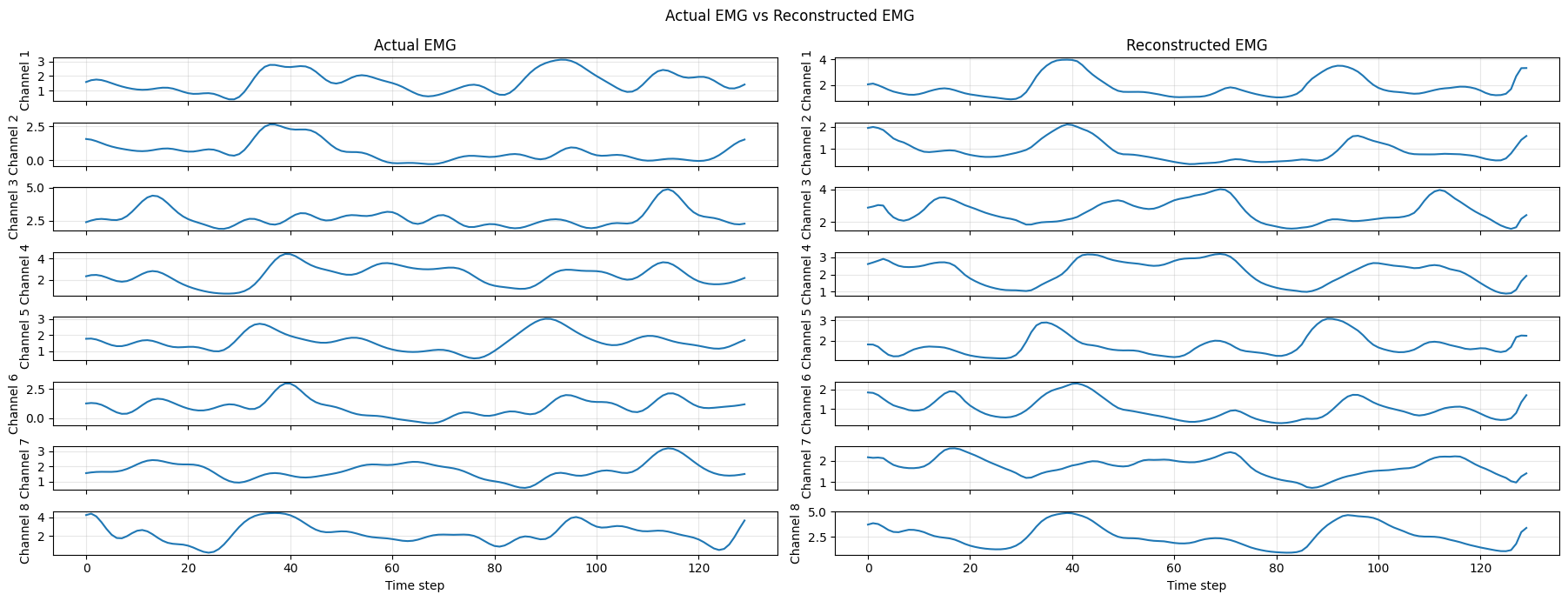}
    \caption{Comparison between the original ground-truth EMG signal and the final reconstructed EMG signal generated from the shared pose embedding only, without using EMG-specific information.}
    \label{fig:emg_pose_emg_signal_comparison}
\end{figure*}

After the intermediate pose was generated, it was passed through the pose encoder to obtain a pose-based embedding. This embedding was then used by the EMG decoder to reconstruct the final EMG signal. For the qualitative comparison shown in Figure~\ref{fig:emg_pose_emg_signal_comparison}, the EMG-specific information branch was not used during decoding and was replaced with a null vector. Therefore, the reconstructed EMG signal was generated only from the shared pose embedding. The reconstructed EMG still preserves the main temporal activation pattern of the original EMG signal to some extent, although some amplitude-level and channel-specific differences remain.

The EMG-level results for the final EMG reconstruction are presented in Table~\ref{tab:emg_pose_emg_signal_results}. Two decoding settings were evaluated. In the first setting, the EMG decoder used both the shared pose-aligned embedding and the EMG-specific information branch. In the second setting, the EMG-specific information branch was replaced with a null vector, so the EMG decoder reconstructed the signal only from the shared pose embedding. As expected, the reconstruction performance was much stronger when EMG-specific information was used. However, even without the EMG-specific branch, the reconstruction remained reasonably informative, with a global cosine similarity of $0.586200$ and a global Pearson correlation of $0.612745$. This indicates that the shared pose embedding still preserves part of the EMG-related motion information, although some muscle-specific activation details are lost without the EMG-specific information branch.

\begin{table}[t]
    \centering
    \caption{EMG-to-pose-to-EMG reconstruction results with and without EMG-specific information.}
    \label{tab:emg_pose_emg_signal_results}
    \resizebox{0.95\linewidth}{!}{
        \begin{tabular}{lcc}
            \hline
            \textbf{Metric} & \textbf{With EMG information} & \textbf{Without EMG information} \\
            \hline
            MSE & 0.004208 & 0.523270 \\
            RMSE & 0.059814 & 0.659350 \\
            MAE & 0.043957 & 0.438987 \\
            NRMSE range & 0.015969 & 0.169199 \\
            NRMSE std & 0.091003 & 0.955496 \\
            Global cosine similarity & 0.997552 & 0.586200 \\
            Mean frame cosine similarity & 0.997453 & 0.605206 \\
            Mean channel cosine similarity & 0.996468 & 0.614220 \\
            Global Pearson correlation & 0.998066 & 0.612745 \\
            Mean channel Pearson correlation & 0.979261 & 0.517336 \\
            \hline
        \end{tabular}
    }
\end{table}

\begin{figure*}[t]
    \centering
    \includegraphics[width=1\linewidth]{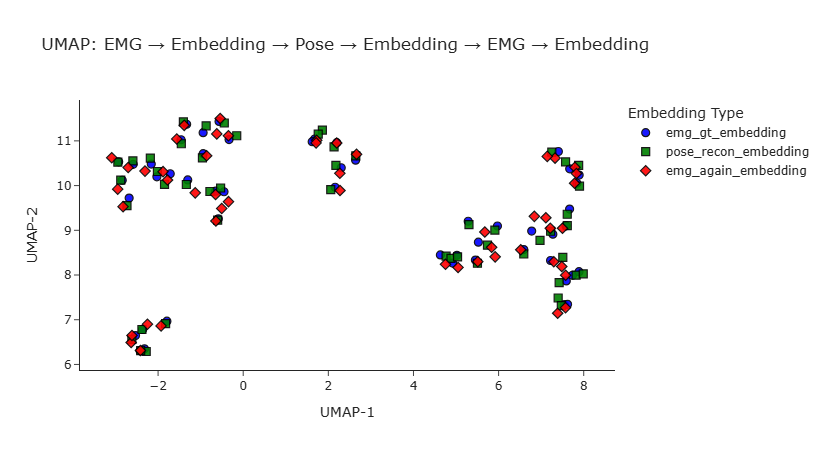}
    \caption{Distribution comparison among the original EMG embedding, intermediate pose embedding, and final reconstructed EMG embedding obtained from the EMG-to-pose-to-EMG cycle.}
    \label{fig:emg_pose_emg_embedding_comparison}
\end{figure*}

Finally, the embeddings from the original EMG, the intermediate pose, and the final reconstructed EMG were compared. As shown in Figure~\ref{fig:emg_pose_emg_embedding_comparison}, the three embedding groups follow the same general distribution. This indicates that the EMG--pose--EMG cycle preserves the shared latent-space structure across both modalities.

\subsection{Pose and IMU Based Testing}
\label{subsec:pose_imu_based_testing}

This subsection evaluates the cross-modal consistency between pose and IMU. Similar to the pose--EMG tests, the purpose is to examine whether the shared embedding space can support cyclic generation between pose sequences and IMU signals.

\subsubsection{Pose to IMU to Pose Testing}
\label{subsubsec:pose_to_imu_to_pose_testing}

In this test, the input pose sequence was first passed through the trained pose encoder to obtain the initial pose embedding. This embedding was then passed through the IMU decoder to generate an IMU signal. Since the input comes from pose, no original IMU-specific information was used during generation. Instead, the IMU decoder generated the signal using only the shared pose embedding along with the learned null IMU-information token.

The generated IMU signal was then passed through the IMU encoder to obtain an IMU-based embedding. Finally, this embedding was passed through the pose decoder to reconstruct the final pose sequence. Therefore, the complete testing cycle can be represented as:
\[
Pose \rightarrow Embedding \rightarrow IMU \rightarrow Embedding \rightarrow Pose.
\]

\begin{figure*}[t]
    \centering
    \includegraphics[width=0.75\linewidth]{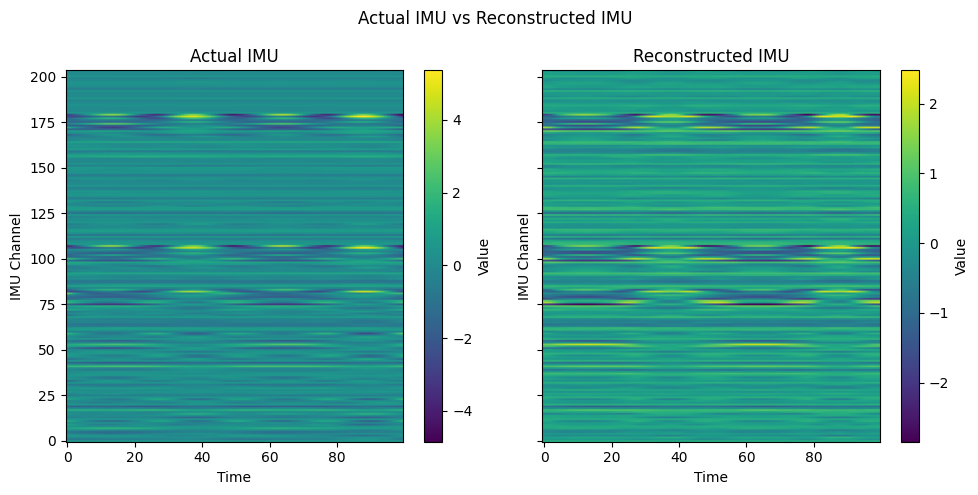}
    \caption{Comparison between ground-truth IMU signals and IMU signals generated from pose embeddings. In this setting, IMU-specific information is not used; only the shared pose embedding is used for IMU generation.}
    \label{fig:pose_to_imu_generated_comparison}
\end{figure*}

Figure~\ref{fig:pose_to_imu_generated_comparison} compares the generated IMU signal with the corresponding ground-truth IMU signal. The generated IMU preserves the main temporal trend of the ground-truth signal, although the reconstruction is less accurate than the EMG case. This is expected because IMU data has a higher-dimensional feature space and contains complex acceleration and orientation-related information. Since only the shared pose embedding is used during generation, some channel-specific variations are not fully recovered.

The quantitative comparison between the generated IMU and ground-truth IMU is presented in Table~\ref{tab:pose_to_imu_generation_results}. The generated IMU achieved an RMSE of $0.812881$ and a range-normalized RMSE of $0.057500$, indicating that the error remains relatively small compared with the overall signal range. The global cosine similarity is $0.641203$, and the global Pearson correlation is $0.639414$, showing that the generated IMU preserves part of the broad signal-level structure of the ground-truth IMU. However, the mean channel cosine similarity of $0.505770$ and mean channel Pearson correlation of $0.365590$ are lower than the global metrics, indicating that channel-wise IMU reconstruction is more difficult from the pose embedding alone.

\begin{table}[t]
    \centering
    \caption{Pose-to-IMU generation results.}
    \label{tab:pose_to_imu_generation_results}
    \resizebox{0.85\linewidth}{!}{
        \begin{tabular}{lc}
            \hline
            \textbf{Metric} & \textbf{Value} \\
            \hline
            MSE & 0.866308 \\
            RMSE & 0.812881 \\
            MAE & 0.545665 \\
            NRMSE range & 0.057500 \\
            NRMSE std & 0.725543 \\
            Global cosine similarity & 0.641203 \\
            Mean frame cosine similarity & 0.651816 \\
            Mean channel cosine similarity & 0.505770 \\
            Global Pearson correlation & 0.639414 \\
            Mean channel Pearson correlation & 0.365590 \\
            \hline
        \end{tabular}
    }
\end{table}

\begin{figure*}[t]
    \centering
    \includegraphics[width=0.85\linewidth]{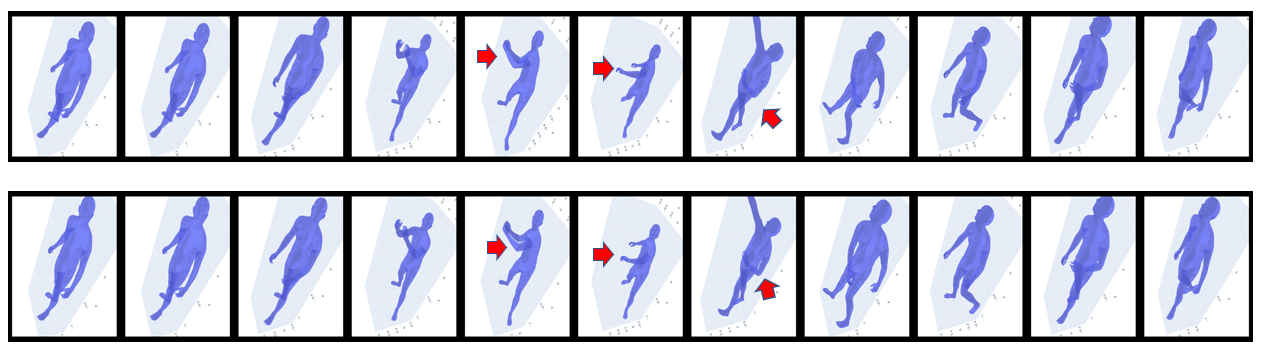}
    \caption{Comparison between the initial input pose and the final reconstructed pose after the full pose-to-IMU-to-pose cycle.}
    \label{fig:pose_to_imu_to_pose_comparison}
\end{figure*}

After generating the IMU signal, the generated IMU was passed through the IMU encoder to obtain an IMU-based embedding. This embedding was then decoded using the pose decoder to reconstruct the final pose sequence. Figure~\ref{fig:pose_to_imu_to_pose_comparison} compares the initial input pose and the final reconstructed pose obtained after the full cycle. The final pose preserves the main posture and movement pattern, although some differences are visible which have been highlighted in the diagram.

The full test dataset was evaluated using pose-level and embedding-level metrics. The results are shown in Table~\ref{tab:pose_imu_pose_cycle_results}. The mean geodesic joint error is $10.005325^\circ$, with a median value of $9.439434^\circ$, indicating that some pose reconstruction error remains after passing through the IMU modality. The mean pose correlation is $0.906499$, showing that the overall pose structure is still preserved. The mean embedding cosine similarity is $0.869837$, which suggests that the final pose embedding remains reasonably close to the initial pose embedding, although some information loss occurs during the pose--IMU--pose cycle.

\begin{table}[t]
    \centering
    \caption{Pose-to-IMU-to-pose cycle testing results.}
    \label{tab:pose_imu_pose_cycle_results}
    \resizebox{0.9\linewidth}{!}{
        \begin{tabular}{lccc}
            \hline
            \textbf{Metric} & \textbf{Mean} & \textbf{Standard Deviation} & \textbf{Median} \\
            \hline
            Geodesic joint error (degree) & 10.005325 & 3.296599 & 9.439434 \\
            Pose correlation & 0.906499 & 0.059537 & 0.927663 \\
            Embedding cosine similarity & 0.869837 & 0.071836 & 0.891747 \\
            \hline
        \end{tabular}
    }
\end{table}

\begin{figure*}[t]
    \centering
    \includegraphics[width=\linewidth]{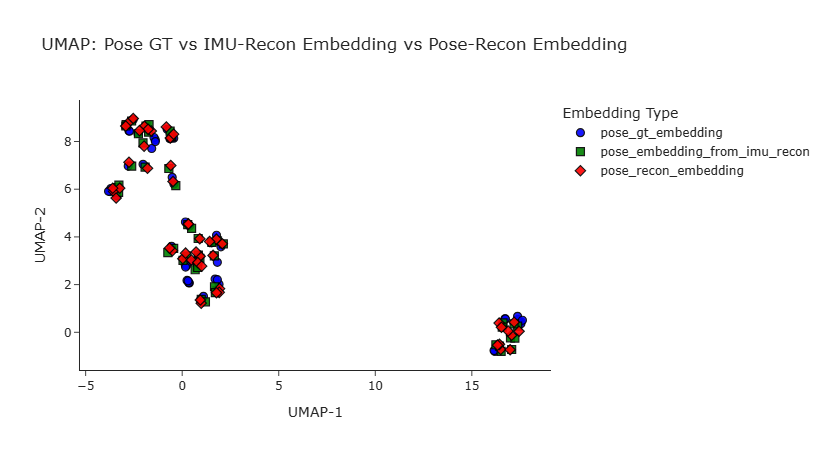}
    \caption{Comparison among the initial pose embedding, the IMU-based embedding, and the final pose embedding obtained after the pose-to-IMU-to-pose cycle.}
    \label{fig:pose_imu_pose_embedding_comparison}
\end{figure*}

Finally, the initial pose embedding, the IMU-based embedding, and the final pose embedding were compared in the shared latent space. As shown in Figure~\ref{fig:pose_imu_pose_embedding_comparison}, the embeddings follow a related distribution which indicates that the pose--IMU alignment is effective. 

\subsubsection{IMU to Pose to IMU Testing}
\label{subsubsec:imu_to_pose_to_imu_testing}

In this test, the input IMU sequence was first passed through the trained IMU encoder to obtain an IMU-based shared embedding. This embedding was then passed through the pose decoder to generate an intermediate pose sequence. The generated pose was then encoded again using the pose encoder, and the resulting embedding was passed through the IMU decoder to reconstruct the final IMU signal. Therefore, the complete testing cycle can be represented as:
\[
IMU \rightarrow Embedding \rightarrow Pose \rightarrow Embedding \rightarrow IMU.
\]

This test evaluates whether IMU signals can be mapped into the shared motion space, used to generate pose, and then converted back into IMU while preserving the main signal and latent-space characteristics.

\begin{figure*}[t]
    \centering
    \includegraphics[width=0.85\linewidth]{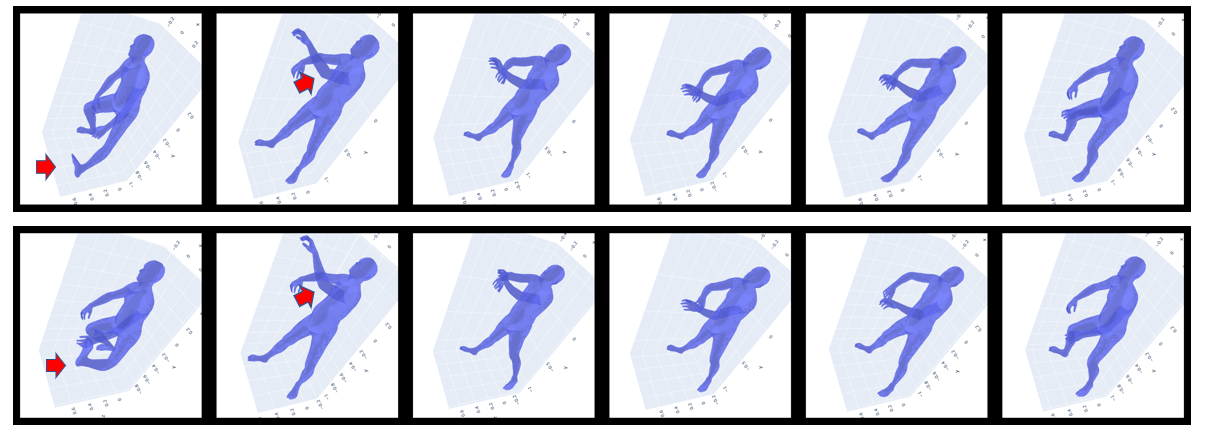}
    \caption{Comparison between the ground-truth pose and the intermediate pose generated from IMU embedding.}
    \label{fig:imu_to_pose_intermediate_comparison}
\end{figure*}

Figure~\ref{fig:imu_to_pose_intermediate_comparison} compares the intermediate generated pose with the corresponding ground-truth pose. The generated pose preserves the main body structure and motion pattern, but some visible differences remain compared with the ground-truth pose.

The pose-level metrics for the intermediate pose are presented in Table~\ref{tab:imu_to_pose_intermediate_results}. The mean geodesic joint error is $9.812401^\circ$, with a median value of $8.951183^\circ$, showing that the generated pose has a moderate joint-rotation difference from the ground truth. The mean pose correlation is $0.903209$, indicating that the overall pose structure is still preserved. The mean embedding cosine similarity is $0.858872$, suggesting that the generated pose remains reasonably consistent with the IMU-derived embedding in the shared latent space, although some information loss occurs during IMU-to-pose generation.

\begin{table}[t]
    \centering
    \caption{IMU-to-pose intermediate generation results.}
    \label{tab:imu_to_pose_intermediate_results}
    \resizebox{0.9\linewidth}{!}{
        \begin{tabular}{lccc}
            \hline
            \textbf{Metric} & \textbf{Mean} & \textbf{Standard Deviation} & \textbf{Median} \\
            \hline
            Geodesic joint error (degree) & 9.812401 & 3.652486 & 8.951183 \\
            Pose correlation & 0.903209 & 0.075544 & 0.929761 \\
            Embedding cosine similarity & 0.858872 & 0.089761 & 0.892304 \\
            \hline
        \end{tabular}
    }
\end{table}

\begin{figure*}[t]
    \centering
    \includegraphics[width=0.85\linewidth]{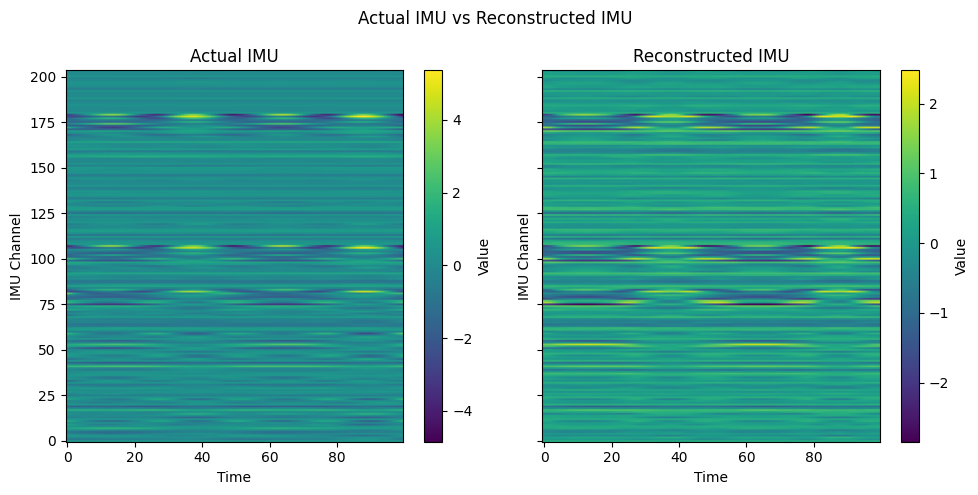}
    \caption{Comparison between the original ground-truth IMU signal and the final reconstructed IMU signal after the IMU-to-pose-to-IMU cycle.}
    \label{fig:imu_pose_imu_signal_comparison}
\end{figure*}

After the intermediate pose was generated, it was passed through the pose encoder to obtain a pose-based embedding. This embedding was then used by the IMU decoder to reconstruct the final IMU signal. For the qualitative comparison shown in Figure~\ref{fig:imu_pose_imu_signal_comparison}, the IMU-specific information branch was not used during decoding and was replaced with a null vector. Therefore, the reconstructed IMU signal was generated only from the shared embedding. The reconstructed IMU signal still preserves the broad temporal pattern of the original signal to a reasonable extent, although some channel-wise variations are harder to recover without the IMU-specific information branch.

The IMU-level results are presented in Table~\ref{tab:imu_pose_imu_signal_results}. Two decoding settings were evaluated. In the first setting, the IMU decoder used both the shared embedding and the IMU-specific information branch. In the second setting, the IMU-specific information branch was replaced with a null vector, so the IMU decoder reconstructed the signal only from the shared embedding. As expected, using IMU-specific information produced stronger reconstruction performance, with an RMSE of $0.465237$, a global cosine similarity of $0.898358$, and a global Pearson correlation of $0.897945$. However, even without the IMU-specific information branch, the reconstruction remained decent at the global level, with a global cosine similarity of $0.769528$ and a global Pearson correlation of $0.768594$. This suggests that the shared embedding preserves a meaningful amount of IMU-related motion information, although the lower mean channel Pearson correlation of $0.443442$ shows that some sensor-specific channel variations are difficult to recover without the IMU-specific branch.

\begin{table}[t]
    \centering
    \caption{IMU-to-pose-to-IMU reconstruction results with and without IMU-specific information.}
    \label{tab:imu_pose_imu_signal_results}
    \resizebox{0.95\linewidth}{!}{
        \begin{tabular}{lcc}
            \hline
            \textbf{Metric} & \textbf{With IMU information} & \textbf{Without IMU information} \\
            \hline
            MSE & 0.255176 & 0.555221 \\
            RMSE & 0.465237 & 0.676624 \\
            MAE & 0.307787 & 0.437665 \\
            NRMSE range & 0.035860 & 0.049705 \\
            NRMSE std & 0.433665 & 0.624490 \\
            Global cosine similarity & 0.898358 & 0.769528 \\
            Mean frame cosine similarity & 0.902363 & 0.778728 \\
            Mean channel cosine similarity & 0.767069 & 0.608730 \\
            Global Pearson correlation & 0.897945 & 0.768594 \\
            Mean channel Pearson correlation & 0.615206 & 0.443442 \\
            \hline
        \end{tabular}
    }
\end{table}

\begin{figure*}[t]
    \centering
    \includegraphics[width=0.85\linewidth]{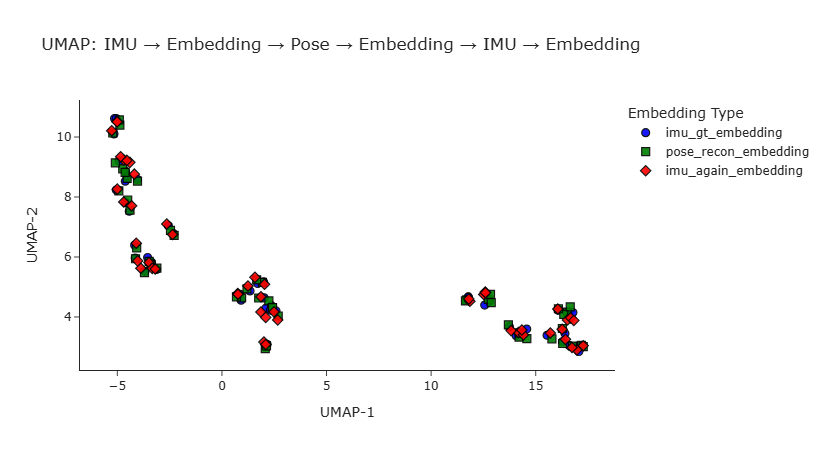}
    \caption{Distribution comparison among the original IMU embedding, intermediate pose embedding, and final reconstructed IMU embedding obtained from the IMU-to-pose-to-IMU cycle.}
    \label{fig:imu_pose_imu_embedding_comparison}
\end{figure*}

Finally, the embeddings from the original IMU, the intermediate pose, and the final reconstructed IMU were compared. As shown in Figure~\ref{fig:imu_pose_imu_embedding_comparison}, the three embedding groups follow a related distribution. This indicates that the IMU--pose--IMU cycle preserves the shared latent-space structure to a reasonable extent.

\subsection{EMG and IMU based Testing}
\subsubsection{EMG to IMU to EMG Testing}
\label{subsec:emg_to_imu_to_emg_testing}

In this test, the input EMG sequence was first passed through the trained EMG encoder to obtain an EMG-based shared embedding. This embedding was then passed through the IMU decoder to generate an intermediate IMU signal. The generated IMU signal was then passed through the IMU encoder to obtain an IMU-based embedding. Finally, this embedding was passed through the EMG decoder to reconstruct the final EMG signal. Therefore, the complete testing cycle can be represented as:
\[
EMG \rightarrow Embedding \rightarrow IMU \rightarrow Embedding \rightarrow EMG.
\]

Since the EMG and IMU datasets are not directly paired, there is no ground-truth IMU signal available for the intermediate IMU generated in this cycle. Therefore, the generated IMU is evaluated indirectly by checking whether it can preserve motion-related information and support reconstruction back into EMG.

\begin{figure*}[t]
    \centering
    \includegraphics[width=\linewidth]{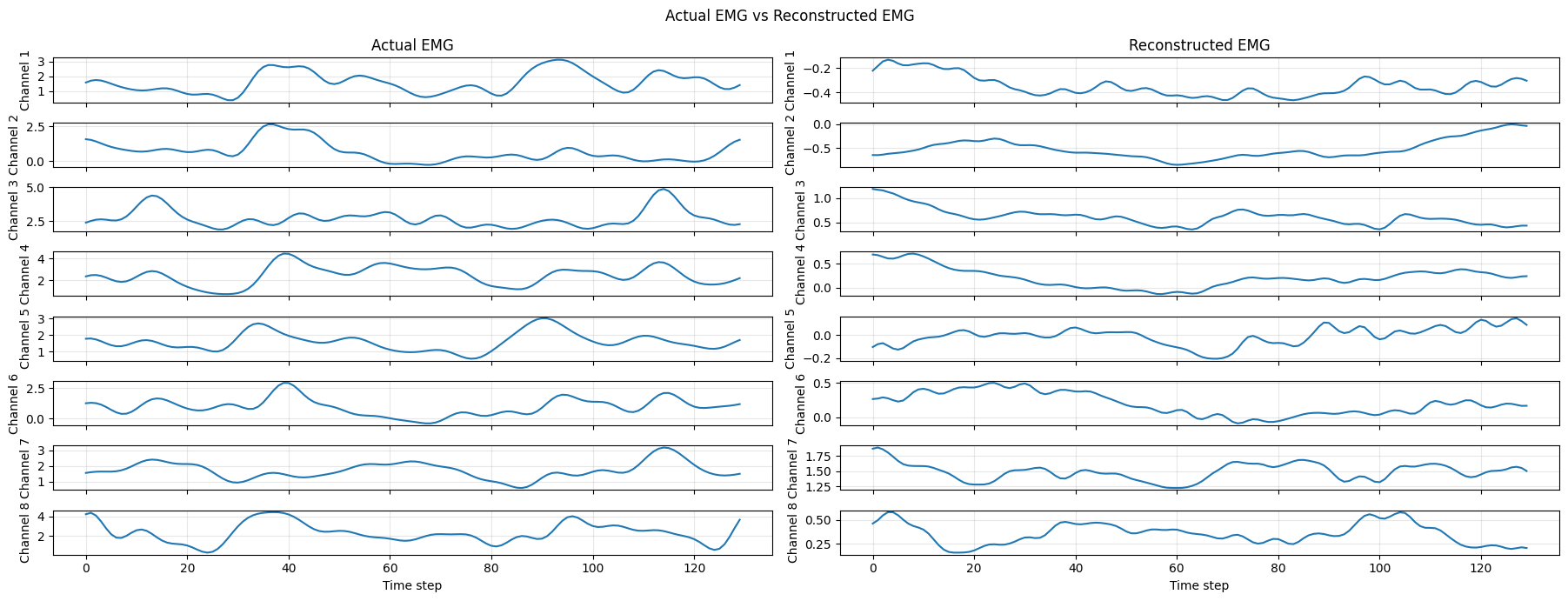}
    \caption{Comparison between the original EMG signal and the final reconstructed EMG signal after the EMG-to-IMU-to-EMG cycle. The reconstructed EMG shown here was generated without using EMG-specific information.}
    \label{fig:emg_imu_emg_signal_comparison}
\end{figure*}

Figure~\ref{fig:emg_imu_emg_signal_comparison} compares the original EMG signal and the final reconstructed EMG signal. In this qualitative comparison, the EMG-specific information branch was not used during the final EMG reconstruction. Instead, the EMG decoder used only the embedding obtained after passing through the IMU modality. As a result, the reconstructed EMG signal differs substantially from the original EMG signal. This suggests that a significant amount of EMG-specific activation information is lost during the EMG-to-IMU-to-EMG cycle when the EMG-specific information branch is removed.

The signal-level comparison results are presented in Table~\ref{tab:emg_imu_emg_signal_results}. Two decoding settings were evaluated. In the first setting, the EMG decoder used both the embedding and the EMG-specific information branch during final reconstruction. In the second setting, the EMG-specific information branch was replaced with a null vector, so the final EMG signal was reconstructed only from the embedding. As expected, the reconstruction performance was much stronger when EMG-specific information was used. Without EMG-specific information, the performance decreased substantially, with an RMSE of $0.805389$, global cosine similarity of $0.287598$, and global Pearson correlation of $0.159373$. This indicates that the embedding alone preserves limited EMG signal-level information after passing through the IMU modality, while much of the muscle-specific activation information is contained in the EMG-specific branch.

\begin{table}[t]
    \centering
    \caption{EMG-to-IMU-to-EMG signal comparison results with and without EMG-specific information.}
    \label{tab:emg_imu_emg_signal_results}
    \resizebox{0.95\linewidth}{!}{
        \begin{tabular}{lcc}
            \hline
            \textbf{Metric} & \textbf{With EMG information} & \textbf{Without EMG information} \\
            \hline
            MSE & 0.019282 & 0.878970 \\
            RMSE & 0.107324 & 0.805389 \\
            MAE & 0.080341 & 0.551431 \\
            NRMSE range & 0.026149 & 0.199819 \\
            NRMSE std & 0.147045 & 1.122861 \\
            Global cosine similarity & 0.994107 & 0.287598 \\
            Mean frame cosine similarity & 0.993538 & 0.333832 \\
            Mean channel cosine similarity & 0.989806 & 0.364944 \\
            Global Pearson correlation & 0.995831 & 0.159373 \\
            Mean channel Pearson correlation & 0.970654 & 0.079617 \\
            \hline
        \end{tabular}
    }
\end{table}

\begin{figure*}[t]
    \centering
    \includegraphics[width=\linewidth]{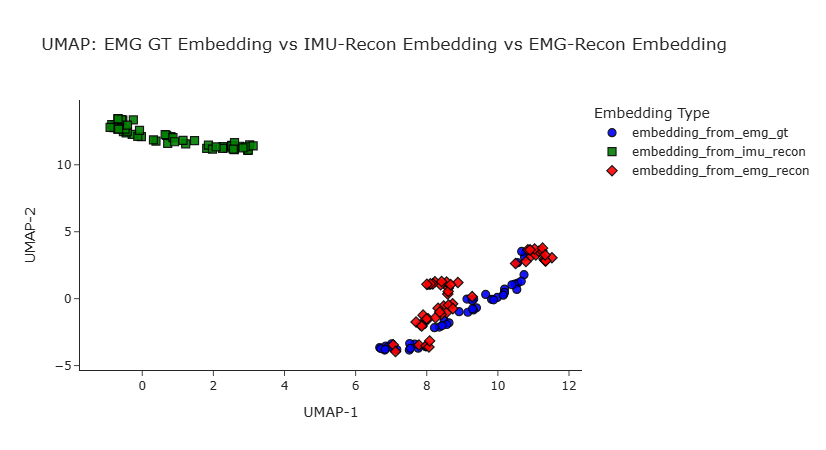}
    \caption{Distribution comparison among the original EMG embedding, generated IMU embedding, and final reconstructed EMG embedding obtained from the EMG-to-IMU-to-EMG cycle.}
    \label{fig:emg_imu_emg_embedding_comparison}
\end{figure*}

The embeddings obtained from the original EMG, the generated IMU, and the final reconstructed EMG were also compared. As shown in Figure~\ref{fig:emg_imu_emg_embedding_comparison}, the original EMG and reconstructed EMG embeddings are related, but their distributions are not strongly aligned. The IMU embedding distribution is farther away, suggesting that EMG and IMU preserve motion-related information differently in the shared latent space.

\begin{figure*}[t]
    \centering
    \includegraphics[width=\linewidth]{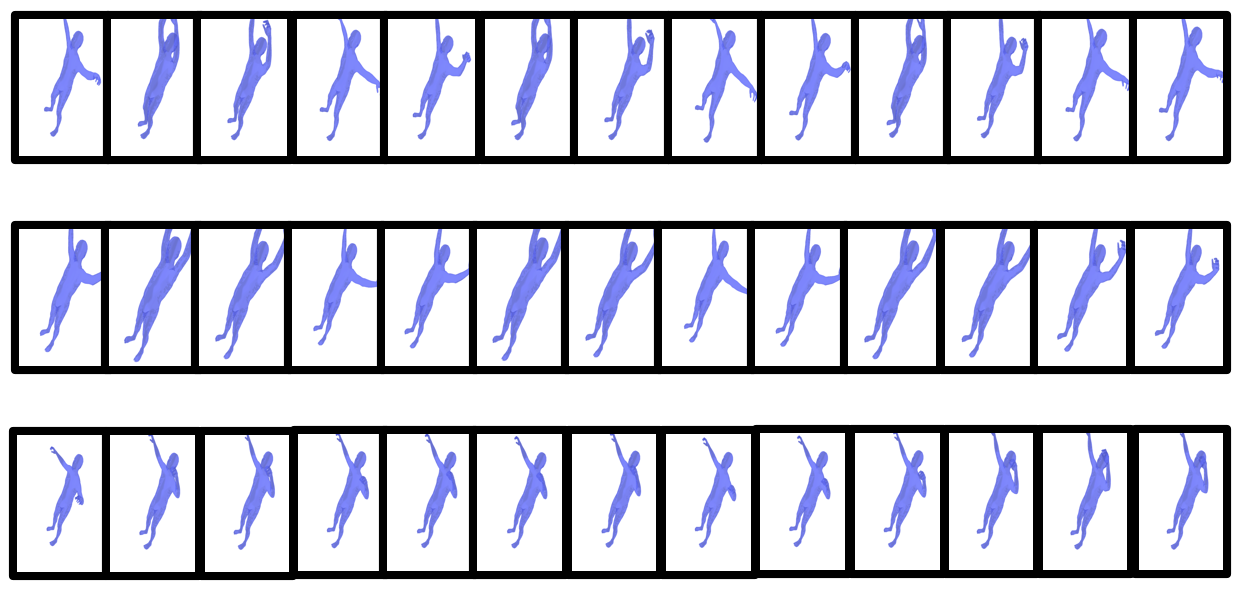}
    \caption{Comparison among pose sequences generated from the original EMG embedding, intermediate IMU embedding, and reconstructed EMG embedding. The reconstructed EMG used for this comparison was generated without EMG-specific information.}
    \label{fig:emg_imu_emg_pose_comparison}
\end{figure*}

Although the final EMG signal is not reconstructed very closely when EMG-specific information is removed, the underlying motion information is still preserved to some extent. This can be observed in Figure~\ref{fig:emg_imu_emg_pose_comparison}, where pose sequences generated from the original EMG embedding, intermediate IMU embedding, and reconstructed EMG embedding show similar motion patterns. In this pose comparison, the reconstructed EMG was also generated without using EMG-specific information. This indicates that even when raw EMG signal reconstruction is weak, the shared embedding space can still retain part of the main motion structure across EMG and IMU modalities.

\subsubsection{IMU to EMG to IMU Testing}
\label{subsec:imu_to_emg_to_imu_testing}

In this test, the input IMU sequence was first passed through the trained IMU encoder to obtain an IMU-based shared embedding. This embedding was then passed through the EMG decoder to generate an intermediate EMG signal. The generated EMG signal was then passed through the EMG encoder to obtain an EMG-based embedding. Finally, this embedding was passed through the IMU decoder to reconstruct the final IMU signal. Therefore, the complete testing cycle can be represented as:
\[
IMU \rightarrow Embedding \rightarrow EMG \rightarrow Embedding \rightarrow IMU.
\]

This test evaluates whether IMU information can be transferred through the EMG modality while preserving the main motion-related structure. Since IMU and EMG represent different physiological and motion-related properties, exact signal-level reconstruction is difficult. Therefore, the results are analyzed using signal similarity, embedding distribution, and pose-level consistency.

\begin{figure*}[t]
    \centering
    \includegraphics[width=\linewidth]{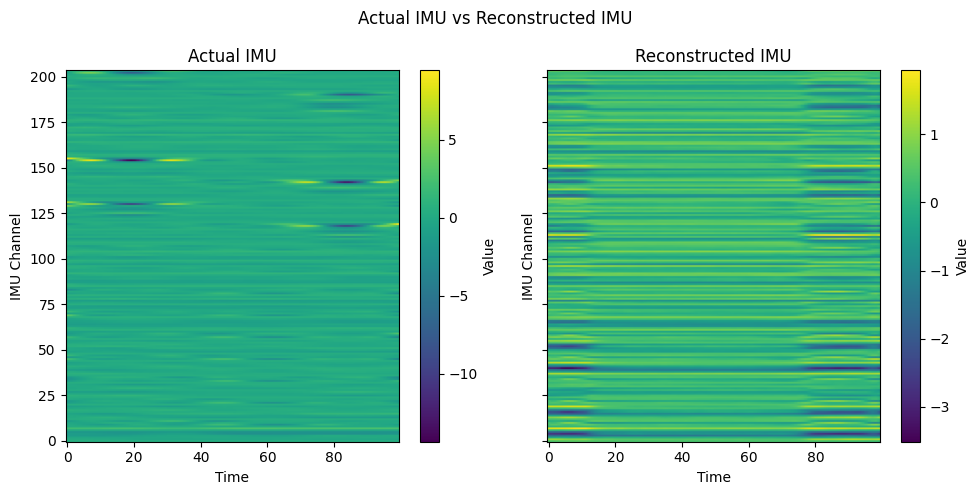}
    \caption{Comparison between the original IMU signal and the final reconstructed IMU signal after the IMU-to-EMG-to-IMU cycle. The reconstructed IMU shown here was generated without using IMU-specific information.}
    \label{fig:imu_emg_imu_signal_comparison}
\end{figure*}

Figure~\ref{fig:imu_emg_imu_signal_comparison} compares the original IMU signal and the final reconstructed IMU signal after the full cycle. In this qualitative comparison, the IMU-specific information branch was not used during the final IMU reconstruction. Instead, the IMU decoder used only the embedding obtained after passing through the EMG modality. As a result, the reconstructed IMU signal differs substantially from the original IMU signal. This suggests that a significant amount of IMU-specific acceleration and orientation information is lost during the IMU-to-EMG-to-IMU cycle when the IMU-specific information branch is removed.

The IMU signal-level comparison results are presented in Table~\ref{tab:imu_emg_imu_signal_results}. Two decoding settings were evaluated. In the first setting, the IMU decoder used both the embedding and the IMU-specific information branch during final reconstruction. In the second setting, the IMU-specific information branch was replaced with a null vector, so the final IMU signal was reconstructed only from the embedding. As expected, the reconstruction performance was stronger when IMU-specific information was used. Without IMU-specific information, the performance decreased substantially, with an RMSE of $1.199074$, global cosine similarity of $0.116529$, and global Pearson correlation of $0.116591$. This indicates that the embedding alone retains very limited raw IMU signal information after passing through the EMG modality, while much of the sensor-specific IMU information is stored in the IMU-specific branch.

\begin{table}[t]
    \centering
    \caption{IMU-to-EMG-to-IMU signal comparison results with and without IMU-specific information.}
    \label{tab:imu_emg_imu_signal_results}
    \resizebox{0.95\linewidth}{!}{
        \begin{tabular}{lcc}
            \hline
            \textbf{Metric} & \textbf{With IMU information} & \textbf{Without IMU information} \\
            \hline
            MSE & 0.550538 & 1.535034 \\
            RMSE & 0.705291 & 1.199074 \\
            MAE & 0.499040 & 0.877035 \\
            NRMSE range & 0.056834 & 0.097104 \\
            NRMSE std & 0.671156 & 1.169077 \\
            Global cosine similarity & 0.740534 & 0.116529 \\
            Mean frame cosine similarity & 0.736936 & 0.121131 \\
            Mean channel cosine similarity & 0.610850 & 0.097400 \\
            Global Pearson correlation & 0.739500 & 0.116591 \\
            Mean channel Pearson correlation & 0.514082 & 0.046328 \\
            \hline
        \end{tabular}
    }
\end{table}

\begin{figure*}[t]
    \centering
    \includegraphics[width=\linewidth]{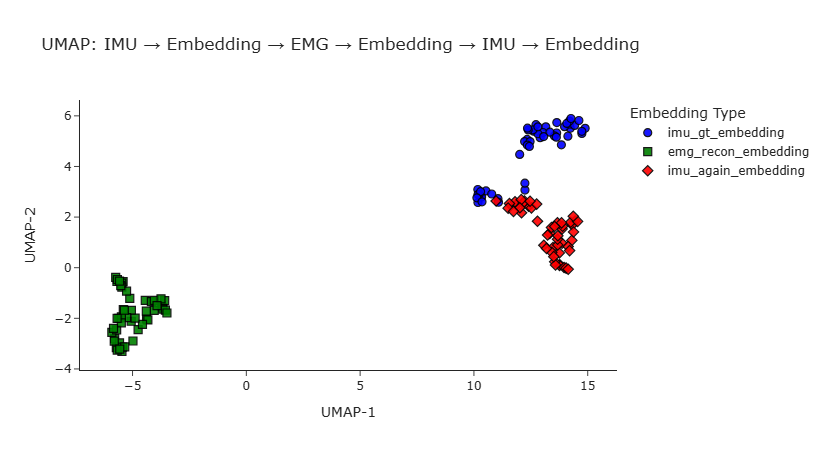}
    \caption{Distribution comparison among the original IMU embedding, generated EMG embedding, and final reconstructed IMU embedding obtained from the IMU-to-EMG-to-IMU cycle.}
    \label{fig:imu_emg_imu_embedding_comparison}
\end{figure*}

The embeddings obtained from the original IMU, the generated EMG, and the final reconstructed IMU were also compared. As shown in Figure~\ref{fig:imu_emg_imu_embedding_comparison}, the original IMU and reconstructed IMU embeddings show partial alignment, while the EMG embedding distribution is somewhat separated. This suggests that the EMG pathway preserves some motion-related information, but it does not fully retain the IMU-specific latent characteristics.

\begin{figure*}[t]
    \centering
    \includegraphics[width=\linewidth]{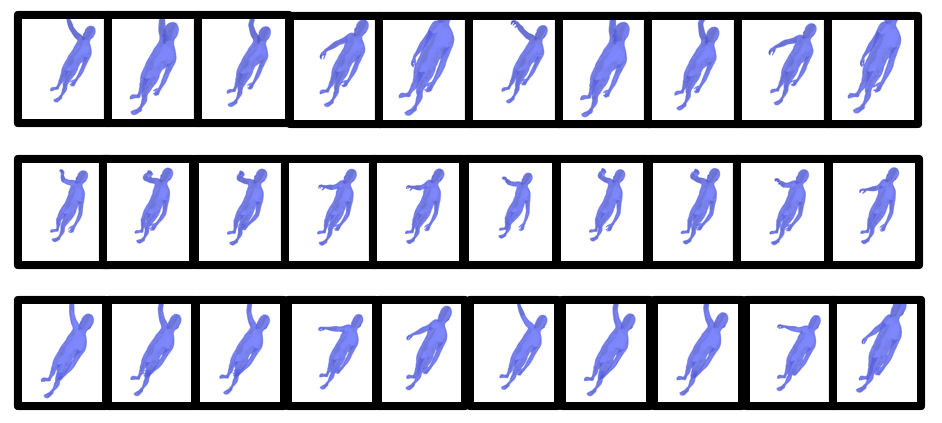}
    \caption{Comparison among pose sequences generated from the original IMU embedding, generated EMG embedding, and reconstructed IMU embedding. The reconstructed IMU used for this comparison was generated without IMU-specific information.}
    \label{fig:imu_emg_imu_pose_comparison}
\end{figure*}

Although the IMU signal is poorly reconstructed at the raw signal level when IMU-specific information is removed, the underlying motion information is still preserved to some extent. Figure~\ref{fig:imu_emg_imu_pose_comparison} compares pose sequences generated from the original IMU embedding, the generated EMG embedding, and the reconstructed IMU embedding. In this pose comparison, the reconstructed IMU was generated without using IMU-specific information. The generated poses show similar motion patterns, indicating that the shared embedding space can still preserve part of the main movement structure even when signal-level reconstruction contains substantial differences.

\subsection{Text Decoder and Encoder Evaluation}
\subsubsection{Text Decoder Evaluation}
The text decoder is trained to generate textual descriptions from the learned latent representations. It is evaluated using negative log-likelihood (NLL) loss, which is commonly used for language modeling and is directly related to perplexity \cite{logFormulaRef}. The decoder achieves a training loss of \textbf{2.6839} and a validation loss of \textbf{2.9492}.

The vocabulary contains \textbf{9,568} unique tokens. A uniform random predictor over this vocabulary would have an NLL of approximately
\[
\log(9568) \approx 9.17.
\]
Since both the training and validation losses are much lower than this value, the decoder predicts the correct tokens much better than a uniform random baseline. The small gap between training and validation loss also suggests stable training and reasonable generalization.
			
			
			
			

\begin{figure*}[H]
	\centering
	\includegraphics[width=0.85\linewidth]{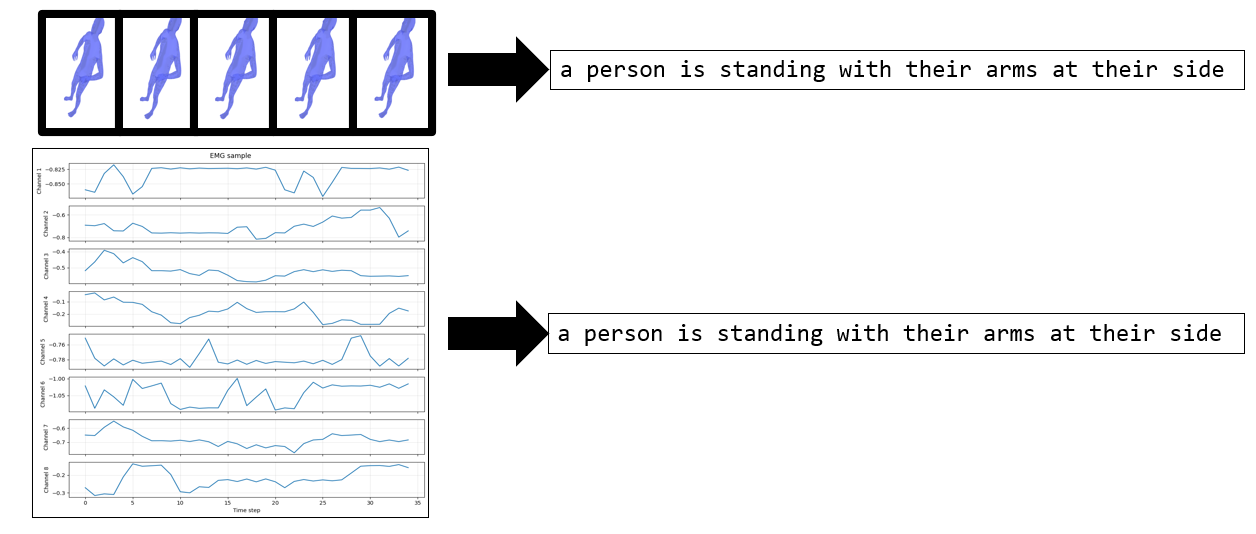}
	\caption{Qualitative example of text generation from pose and EMG inputs. The pose and EMG signals are embedded using their respective encoders and decoded into the same natural language description from a randomly selected sample.}
	\label{fig:text_decoder_pose_emg}
\end{figure*}

For qualitative evaluation, Figure~\ref{fig:text_decoder_pose_emg} shows an example of text generation from pose and EMG inputs. In this example, the pose and EMG signals are first embedded into the shared latent space using their respective encoders. The resulting embeddings are then passed to the text decoder. As observed from a randomly selected sample, both the pose-based and EMG-based embeddings generate the same sentence: \emph{``a person is standing with their arms at their side''}. This indicates that the modality-specific encoders learn semantically aligned representations that can be decoded into consistent textual descriptions. It is important to note that the paired pose--EMG dataset was never used for training the text decoder, demonstrating that the decoder can generalize to embeddings produced from unseen modality combinations.

\begin{figure*}[H]
	\centering
	\includegraphics[width=0.85\linewidth]{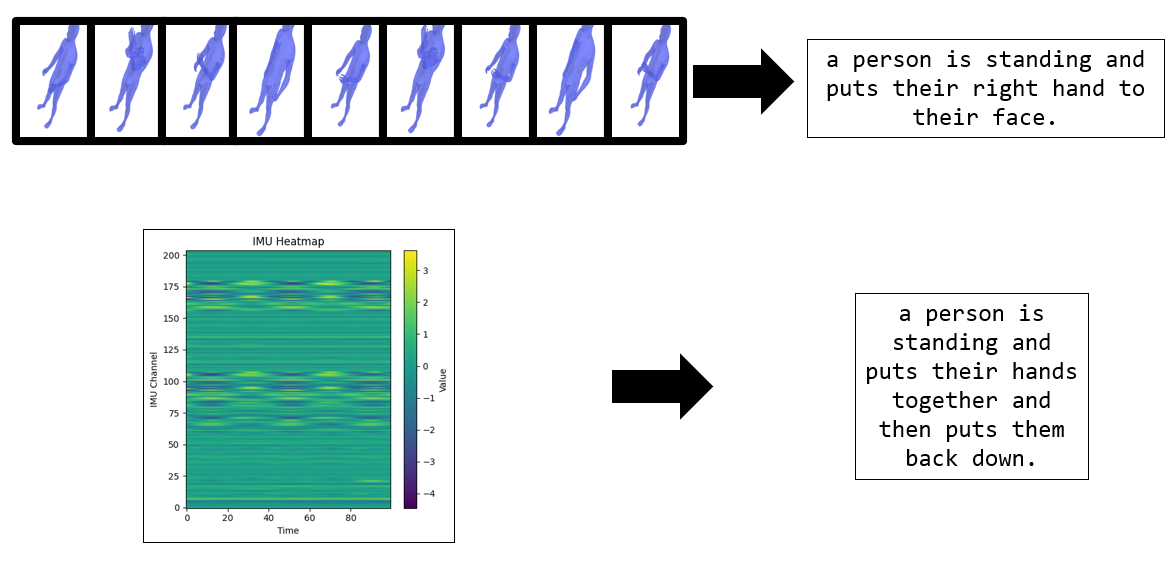}
	\caption{Qualitative example of text generation from pose and IMU inputs. Although the generated sentences are not exactly identical, both correctly describe the underlying motion, showing cross-modal semantic consistency.}
	\label{fig:text_decoder_pose_imu}
\end{figure*}

Similarly, Figure~\ref{fig:text_decoder_pose_imu} shows text generation from pose and IMU inputs. The pose and IMU signals are embedded into the shared latent space using their corresponding encoders and are then decoded into text using the same text decoder. In this case, the generated sentences are not identical; however, both descriptions capture the underlying motion, where the person raises a hand near the face and then places one hand on top of the other. This result further supports the semantic consistency of the learned latent space across modalities.

The paired pose--IMU dataset was not used to train the text decoder. Therefore, the generated descriptions suggest that the decoder can produce meaningful motion-related text from latent embeddings generated by encoders trained on different sensor modalities.

\subsubsection{Text Encoder Evaluation}
The text encoder is evaluated by reconstructing motion sequences from textual inputs. Given a textual description describing a specific action (e.g., a person running), the text encoder maps the input sentence into the shared latent embedding space, which is subsequently decoded into a motion sequence.

\begin{figure*}[H]
	\centering
	\includegraphics[width=0.95\linewidth]{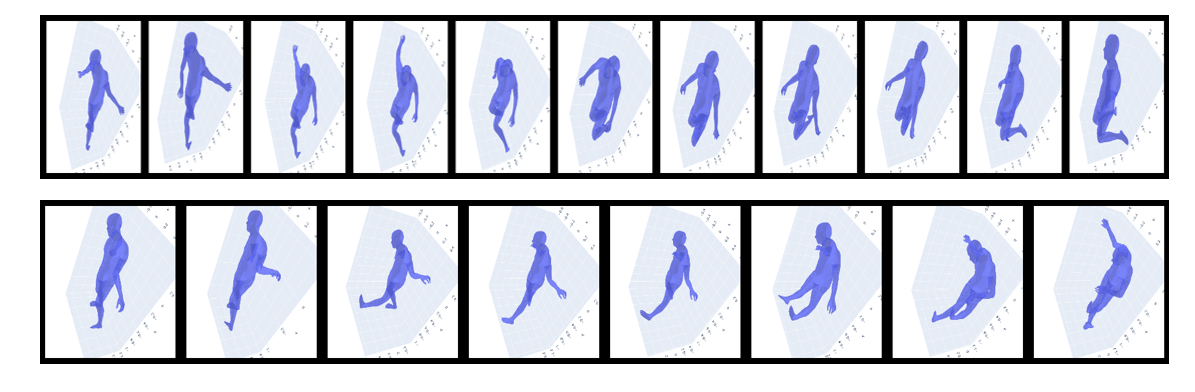}
	\caption{Qualitative evaluation of the text encoder. Two pose sequences generated from embeddings produced by the text encoder using the phrases \emph{“a person is kneeling down”} and \emph{“a person is kicking a ball”}. Although the intended actions are recognizable, the motions exhibit irregular limb movements that significantly distort the overall motion.}
	\label{fig:text_encoder_motion}
\end{figure*}

As shown in Figure~\ref{fig:text_encoder_motion}, the reconstructed motions capture the overall semantic intent of the input text, indicating that the text encoder successfully embeds high-level semantic information relevant to the described action. The generated motion sequences are temporally coherent and clearly reflect the intended activities.

However, observable distortions are present in joint-level configurations. While the primary motion is carried out, several irregular limb movements are evident, which considerably distort the naturalness of the motion. This suggests that although the text encoder captures global motion semantics, detailed kinematic constraints are not strongly enforced when motion is generated solely from textual input.

\subsection{Benchmark Comparison with State-of-the-Art Methods}

\subsubsection{Comparative Performance on the Pose--Text HumanML3D Dataset}

This subsubsection presents a benchmark comparison on the Pose--Text \textit{HumanML3D} dataset using standard captioning metrics. We report BLEU-1, BLEU-4 \cite{bleuRef}, ROUGE-L \cite{rougeRef}, and BERTScore \cite{bertScoreRef}, where higher values indicate better agreement between predicted and reference captions.

\begin{table*}[t]
\centering
\caption{Comparative performance on the Pose--Text HumanML3D dataset. Higher is better for all metrics.}
\label{tab:humanml3d_pose_text_comparison}
\small
\begin{tabular}{lcccc}
\hline
\textbf{Model} & \textbf{BLEU-1} & \textbf{BLEU-4} & \textbf{ROUGE-L} & \textbf{BERTScore} \\
\hline
Our model & 23.88 & 6.95 & 31.49 & 39.65 \\
Guided Attention for Interpretable Motion Captioning \cite{resultTableRef1} & 69.9 & 25.0 & 55.3 & 40.3 \\
TM2T \cite{resultTableRef2} & 61.7 & 22.3 & 49.2 & 37.8 \\
\hline
\end{tabular}
\end{table*}

As shown in Table~\ref{tab:humanml3d_pose_text_comparison}, our model achieves a BERTScore of \textbf{39.65} on the HumanML3D dataset, which is close to the reported performance of prior state-of-the-art methods. This indicates that the pose encoder and text decoder effectively preserve the underlying semantic content of the textual descriptions. Although the BLEU-1, BLEU-4, and ROUGE-L scores are comparatively lower, this is partly due to the lexical and syntactic mismatch between the generated captions and the reference annotations. These metrics rely heavily on exact word overlap or subsequence matching; therefore, semantically correct predictions may still receive low scores when they use different wording from the ground-truth caption.

\begin{figure*}[t]
	\centering
	\includegraphics[width=0.85\linewidth]{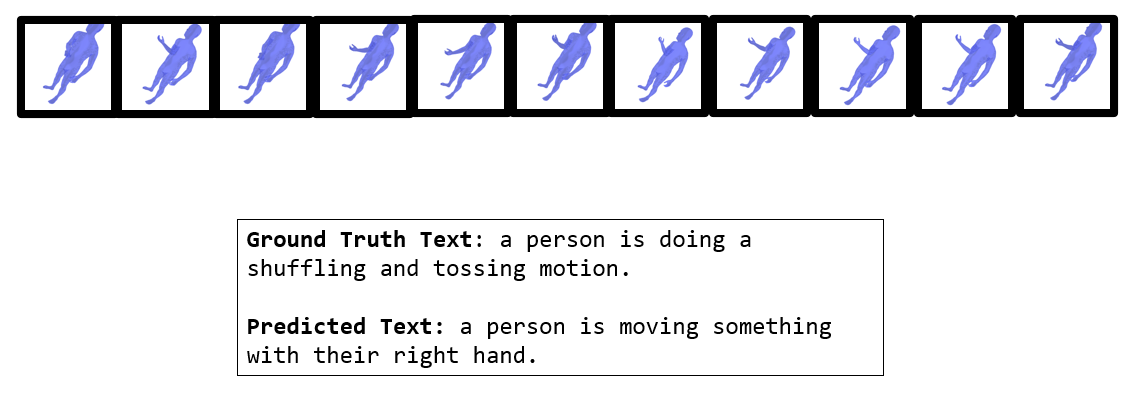}
	\caption{Example comparison between the ground-truth and predicted text generated from a pose input. Although the predicted caption differs from the ground-truth annotation in wording, it correctly describes the main visual action involving right-hand object manipulation.}
	\label{fig:gt_pred_pose_text}
\end{figure*}

Figure~\ref{fig:gt_pred_pose_text} illustrates this limitation using an individual sample from the dataset. The ground-truth caption is: \emph{``a person is doing a shuffling and tossing motion.''} The predicted caption is: \emph{``a person is moving something with their right hand.''} Although the two captions differ lexically, the visual pose clearly shows that the person is moving the right hand while holding or manipulating an object. In this case, the phrase \emph{``shuffling and tossing motion''} can be understood as a colloquial or annotation-specific description of a hand-based object manipulation action. The predicted caption does not reproduce the same wording, but it still captures the main semantic components of the motion, namely the actor, the right-hand movement, and the object-directed action.

For this sample, the overlap-based metrics remain relatively low, with BLEU-1 = \textbf{0.333333}, BLEU-4 = \textbf{0.118684}, and ROUGE-L = \textbf{0.352941}. In contrast, the BERTScore is \textbf{0.431709}, reflecting a stronger degree of semantic similarity between the generated and reference descriptions. This example demonstrates that the lower BLEU and ROUGE-L scores do not necessarily indicate incorrect motion understanding. Instead, they show that the model often generates semantically valid captions using alternative expressions, which are penalized by n-gram-based and sequence-overlap-based evaluation metrics.

\subsubsection{Comparative Performance on the Muscle in Action Dataset}
This subsubsection reports a benchmark comparison on the \textit{Muscle in Action} dataset using the 3D keypoint position RMSE metric. Lower RMSE indicates more accurate 3D pose reconstruction.

\begin{table*}[t]
\centering
\caption{Comparative performance on the Muscle in Action dataset using 3D keypoint position RMSE (lower is better).}
\label{tab:mia_3dkeypoint_rmse}
\small
\begin{tabular}{lc}
\hline
\textbf{Model} & \textbf{3D keypoint position RMSE} \\
\hline
Our model & 0.024531 \\
Original authors and dataset collectors \cite{musclesinaction} & 0.0518 \\
\hline
\end{tabular}
\end{table*}

As shown in Table~\ref{tab:mia_3dkeypoint_rmse}, our model achieves a 3D keypoint position RMSE of \textbf{0.024531} on the Muscles in Action dataset. This result provides a direct quantitative comparison with the original baseline reported for the dataset. Since the reported state-of-the-art RMSE is \textbf{0.0518}, our model achieves a lower error and therefore surpasses the existing result. This improvement indicates that the proposed approach can reconstruct 3D keypoint positions more accurately despite the models being engaged in multi modal alignment with several modalities, confirming the effectiveness and reliability of the learned shared representation.

\subsubsection{Comparative Performance on the DIP-IMU Dataset}
This subsection presents a benchmark comparison on the Pose--IMU based \textit{DIP-IMU} dataset using standard rotation error metrics. We report the average rotation error and the corresponding standard deviation, both measured in degrees. Lower values indicate better pose estimation accuracy and stability.

\begin{table*}[t]
\centering
\caption{Comparative performance on the DIP-IMU dataset using average rotation error (lower is better).}
\label{tab:dip_imu_rotation_error}
\small
\begin{tabular}{lcc}
\hline
\textbf{Model} & \textbf{Average rotation error ($^\circ$)} & \textbf{Average rotation std ($^\circ$)} \\
\hline
Our model & 10.94 & 4.1647 \\
Original authors and dataset collectors \cite{dipimu} & 17.54 & 11.54 \\
\hline
\end{tabular}
\end{table*}

As shown in Table~\ref{tab:dip_imu_rotation_error}, our model achieves an average rotation error of $\boldsymbol{10.94^{\circ}}$ on the DIP-IMU dataset. This is lower than the state-of-the-art result of $\boldsymbol{17.54^{\circ}}$ reported by the original authors, showing that the proposed method surpasses the existing benchmark in terms of mean rotation error. In addition, our method produces more consistent rotation estimates, with a substantially lower standard deviation of $\boldsymbol{4.1647^{\circ}}$ compared to $\boldsymbol{11.54^{\circ}}$ for the state-of-the-art approach. These results indicate that the proposed model improves both the accuracy and stability of pose estimation from IMU data.

\section{Conclusion}
\label{conclusion}
In this research, we introduced a multimodal framework for aligning and generating data across four modalities, including 3D keypoint sequences, EMG signals, IMU signals, and text. To the best of our knowledge, this is the first research work where all of these four modalities have been considered together. Moreover, XAI techniques were used in this work, which were not included in any of the previous works reviewed during the survey.

A key challenge in this research was the use of unpaired datasets. Despite this constraint, the reconstruction experiments, cyclic cross-modal consistency evaluations, and latent-space analyses showed that meaningful and stable alignment and generation were achieved. The proposed framework performed well in several generation settings. In particular, pose-to-EMG, pose-to-IMU, and pose-to-text generation worked effectively. Similarly, EMG-to-pose and IMU-to-pose generation also produced good results, showing that the EMG and IMU encoders were able to preserve motion-related information in the shared latent space. Although the text modality was aligned using pose, text could also be generated from EMG and IMU embeddings, which further indicates that the sensor encoders were able to capture motion-related semantic information. For the text encoder, the generated pose was able to capture the overall movement described in the input text, but the generated motion was not always visually smooth or accurate in terms of joint-level details, as discussed earlier.

The results further showed that EMG-to-IMU and IMU-to-EMG generation preserved the motion properties to a considerable extent during the cyclic generation. When both the shared motion embedding and the corresponding signal-specific information were used, the generated signals were of better quality. However, when the signal-specific information was not provided, the quality of the generated EMG or IMU signal deteriorated, although the generated signal still retained some motion-related characteristics. This indicates that the shared latent space captures the general motion information, but signal-specific information is still important for generating high-quality sensor signals. Overall, the proposed framework managed to outperform some previous state-of-the-art research works and, in other cases, closely matched their performance in terms of several evaluation metrics.

While the proposed framework shows encouraging performance, several limitations remain. Firstly, although the text encoder captures the overall semantic nature of motion descriptions, it does not always sufficiently model joint-level motion. As a result, the pose generated from text embeddings can capture the intended movement, but deviations in joint configurations are occasionally observed, particularly in limb movements. Moreover, although four modalities are considered in this study, other potentially useful sources of information, such as vision-based features, force or pressure sensing, or additional physiological signals, were not included. Incorporating these modalities could further enrich the shared latent representation and improve robustness. Furthermore, the text encoder and the text decoder could not be utilized for cyclic cross-modal consistency evaluations along with the 3D pose sequence, EMG, and IMU signals due to the limitations of the text encoder. Finally, for signal-to-signal generation, the quality of the generated signal decreased when the target signal-specific information was not available, showing that further improvement is needed for generating high-quality EMG or IMU signals from only the shared motion embedding.

Future research can extend this framework in several directions. One natural extension is to incorporate additional modalities into the shared embedding space, thereby increasing the scope of multimodal generation and improving generalization. In future work, we will focus on improving text encoding strategies to better support motion generation and reduce pose angle deviations. This improvement will also help in conducting cross-modal consistency evaluations for the text encoder and text decoder. Moreover, methods can be adapted to obtain or estimate the signal-specific information from the shared latent space or through other auxiliary techniques. This can help improve EMG-to-IMU and IMU-to-EMG generation when the target signal-specific information is not directly available. Together, these directions have the potential to further strengthen the robustness and applicability of the proposed multimodal framework.



\printcredits

\bibliographystyle{model1-num-names}

\bibliography{cas-refs}



\bio{authorImages/aadeeb}
Md Shadman Aadeeb received his B.Sc. degree in computer science and engineering from the Military Institute of Science and Technology (MIST), Dhaka, Bangladesh, and his M.Sc. degree in computer science and engineering from United International University (UIU), Dhaka, Bangladesh. He is currently an Assistant Professor with the Department of Computer Science and Engineering, UIU. He is the author of twelve peer-reviewed publications in international journals and conferences. His research interests include human–computer interaction (HCI), multimodal deep learning, computer vision, and explainable artificial intelligence.
\endbio

\bio{authorImages/riasat_azim}
Dr. Riasat Azim is an Assistant Professor in the Department of Computer Science and Engineering at United International University (UIU) in Dhaka, Bangladesh, where he teaches and mentors undergraduate students. He holds a Ph.D. in Computer Science and Technology from Hunan University, China. His research spans bioinformatics, genomics, single-cell RNA sequencing, deep learning, and medical computing, with several journal and conference publications in these areas.  He leads cutting-edge projects on AI-based cancer prediction and spatial transcriptomics, contributing to interdisciplinary research at the intersection of computer science and biology.
\endbio

\bio{authorImages/swakkhar_shatabda}
Swakkhar Shatabda received his Ph.D. from Griffith University, Australia, where he worked as a Graduate Researcher at the Queensland Research Laboratory, NICTA. Before pursuing his Ph.D., he completed his B.Sc. in Computer Science and Engineering from the Bangladesh University of Engineering and Technology (BUET) in 2007. His research interests include AI search, optimization, applied machine learning, algorithms, and computational biology. His work has been published in prestigious journals and forefront conferences in the relevant fields.  He also serves as an academic editor for PLOS ONE. In addition, Professor Shatabda is affiliated with the Board of Accreditation for Engineering and Technical Education (BAETE) of The Institution of Engineers, Bangladesh (IEB), where he holds the position of Director of Quality Assurance.
\endbio

\end{document}